\pdfoutput=1
\documentclass{article}

\PassOptionsToPackage{numbers,compress}{natbib}
\usepackage[main, final]{neurips_2026}

\usepackage[utf8]{inputenc}
\usepackage[T1]{fontenc}
\usepackage{url}
\usepackage{booktabs}
\usepackage{amsfonts}
\usepackage{nicefrac}
\usepackage{microtype}
\usepackage{graphicx}
\usepackage{amsmath}
\usepackage{float}
\usepackage{multirow}
\usepackage{xcolor}
\usepackage[hidelinks]{hyperref}

\graphicspath{{./images/}{./figures/}}

\newcommand{\defaulttwo}{\texttt{default2}}

\title{Matryoshka Transcoders and Hierarchy Misalignment: When SAE Absorption Protection Does Not Transfer}

\author{
  Quoc Dat Ngo \\
  Adelaide University \\
  \texttt{quocdat.ngo@adelaide.edu.au} \\
  \And
  Hung Nguyen \\
  Adelaide University \\
  \texttt{hung.nguyen@adelaide.edu.au} \\
}

\begin{document}
\maketitle

\begin{abstract}
  Sparse autoencoders (SAEs) decompose activations into sparse, interpretable features and have become a central tool for mechanistic interpretability. Transcoders extend this approach to computation by mapping MLP inputs to MLP outputs, making them attractive for circuit-level analysis. We ask whether a prominent SAE reliability fix, Matryoshka nested-prefix training, transfers to transcoders. In SAEs, Matryoshka training reduces feature absorption by encouraging broad features to appear in early dictionary prefixes. Training Gemma-2-2B MLP transcoders at width 16k under a matched recipe, we find that Matryoshka models form genuine prefix hierarchies but do not inherit this advantage. Flat BatchTopK reconstructs the MLP output better, learns cleaner first-letter features, and has slightly lower full absorption. Our bridge controls recover the expected Matryoshka advantage once the cross-space map is removed, which shows that the failure is specific to predicting MLP outputs from MLP inputs. We identify the mechanism as \textit{hierarchy misalignment}. Prefix losses reward covariance with the reconstruction target, so early transcoder groups prioritize directions that predict the MLP output rather than broad source-space semantic parents. When we add a source-space term to the loss, full absorption falls by a factor of 5 to 17 in both Matryoshka and BatchTopK transcoders at the tested layers where source and target letter geometry diverge, but Matryoshka does not regain a consistent advantage. Our results show that hierarchical sparse-dictionary objectives do not preserve interpretability properties by default. For dictionaries that map between activation spaces, the key question is not whether a hierarchy forms, but what geometry that hierarchy is trained to organize. Code is available at \url{https://github.com/qdng0/matryoshka-transcoders}.
\end{abstract}

\section{Introduction}
\label{sec:intro}

Mechanistic interpretability is moving from identifying features to explaining the computations of the transformer architecture \cite{olah2020zoom,conmy2023acdc,wang2023ioi,marks2025sparsecircuits,lindsey2025biology,sharkey2025openproblems}. Sparse autoencoders (SAEs) decompose dense activations into a small set of active latents that can be inspected, labeled, and intervened on \cite{elhage2022toy,bricken2023monosemantic,cunningham2023sparse,gao2024scaling,templeton2024scaling}, but they describe \emph{what is present in an activation}, not what an MLP does with it. Transcoders apply the dictionary idea to the second question. Instead of reconstructing the activation they read, they predict the MLP output produced from it \cite{dunefsky2024transcoders,ameisen2025circuit}. Transcoders are therefore a natural tool for circuit analysis, where a feature should explain how the MLP transforms its input into its contribution to the residual stream.

Feature reliability is especially important for circuit-level explanations, since a feature that fails to fire when its concept is present hides the path the computation follows. Chanin et al.\ refer to this failure mode in SAEs as feature absorption, where a broad parent latent stops firing because narrower child latents have already taken over its role \cite{chanin2024absorption}.

Matryoshka SAEs offer a promising mitigation to this problem. They train nested dictionary prefixes, each required to reconstruct the target on its own \cite{kusupati2022mrl,bussmann2025matryoshka}. A latent in the smallest prefix contributes to every reconstruction loss while a latent in the last group contributes to one, so broadly useful features are favoured in early groups and specific-concept features are pushed into the larger prefixes. In SAEBench evaluation, Matryoshka SAEs show substantially better absorption reduction than the other tested architectures, with only minor degradation as dictionary size grows \cite{bussmann2025matryoshka,karvonen2025saebench}. This suggests a natural transfer hypothesis. If Matryoshka protects broad parent features in SAEs, it may also protect them in transcoders, an open question raised by Lindsey et al.\ \cite{lindsey2025landscape}.

We test this hypothesis in a controlled comparison of transcoder architectures on Gemma-2-2B at width 16k, and find that the absorption advantage of Matryoshka SAEs does not carry over. BatchTopK reconstructs the MLP output more accurately and learns cleaner first-letter features, but its slightly lower full absorption is about the size of the variation between training runs. What we find more telling is what does not appear, namely the large drop in absorption that the same objective produces in an SAE. Matryoshka is not uniformly worse either, since it spreads letter signal across several latents and tends to win on fractional absorption, but it seldom concentrates that signal in one parent latent that fires reliably, which is what full absorption tests. We also find that the hierarchy still forms, since prefix FVU improves with every added group, so what fails is its organization rather than its existence.

The hidden assumption is that the prefix reconstructs the same space in which the broad semantic feature lives. SAEs satisfy this assumption since they reconstruct $x$ from $x$, whereas transcoders predict the MLP output update $y$ from $x$. A first-letter feature can be broad and meaningful in the MLP input even though, in the MLP output, ``S'' tokens with different downstream roles, such as names and common words, are written into different directions. The Matryoshka hierarchy may still form, but prefix losses reward covariance with the reconstruction target, so early transcoder groups organize directions that predict the MLP output rather than the broad input features that the SAE hierarchy carries. We call this \emph{hierarchy misalignment}, since the prefix objective rewards target predictiveness while the absorption benchmark rewards reliable parent latents.

\paragraph{Contributions.}
  \begin{itemize}
    \item We identify \emph{hierarchy misalignment} as a failure mode of nested-prefix dictionary objectives whose reconstruction target lives in a different activation space from the source. The prefix loss rewards latents that covary with the target, and that quantity diverges from source-space parent breadth in the transcoder setting.
    \item We run the first controlled multi-architecture transcoder comparison (Matryoshka, TopK, BatchTopK, JumpReLU, and ReLU on five Gemma-2-2B MLP layers) and find that the Matryoshka SAE absorption advantage does not transfer at 16k width. The absence of that advantage holds across three seeds at three layers, two prefix schedules, and a Llama-3.1-8B check, although at width 32k the layer-12 ordering depends on the seed.
    \item We localize the failure to the cross-space map with SAE bridge controls, and show that early Matryoshka groups hold more target covariance than first-letter signal. Three interventions rule out capacity allocation and target-decoder geometry as sufficient explanations. Adding source reconstruction to the loss lowers absorption in both Matryoshka and BatchTopK transcoders, which suggests that the reconstruction target sets the level of absorption.
  \end{itemize}

\section{Background}
\label{sec:background}

\subsection{Sparse dictionaries and transcoders}
\label{sec:background:transcoders}

For a frozen transformer layer \cite{vaswani2017attention}, let $x \in \mathbb{R}^d$ denote the MLP input activation and let $y \in \mathbb{R}^d$ denote the MLP output update written back to the residual stream. The MLP block in each transformer layer carries a large share of the model's parameters \cite{geva2021kvmemories}, which motivates learning a sparse decomposition of its computation. We use row-vector notation, so $W_{\mathrm{enc}}\in\mathbb{R}^{d\times m}$, $W_{\mathrm{dec}}\in\mathbb{R}^{m\times d}$, and decoder rows are feature directions. A transcoder learns a sparse latent vector $z \in \mathbb{R}^m$ such that
\[
z = g(xW_{\mathrm{enc}} + b_{\mathrm{enc}}), \qquad \hat y = zW_{\mathrm{dec}} + b_{\mathrm{dec}},
\]
where $g(\cdot)$ is the activation function applied to the encoder pre-activations \cite{dunefsky2024transcoders}. Depending on the architecture, this activation function can enforce sparsity directly, or sparsity can be encouraged by an explicit penalty \cite{bricken2023monosemantic,cunningham2023sparse,gao2024scaling,bussmann2024batchtopk,rajamanoharan2024gated,rajamanoharan2024jumprelu}. All variants share the target-space reconstruction term
\[
\mathcal{L}_{\mathrm{recon}}
=
\mathbb{E}\|y-\hat y\|_2^2 .
\]
Unlike an SAE, where the encoder and decoder share a single activation space, a transcoder maps between two.

\subsection{Matryoshka sparse dictionaries}
\label{sec:background:matryoshka}

Matryoshka sparse dictionaries adapt the Matryoshka representation-learning idea \cite{kusupati2022mrl} to sparse dictionary models by arranging latent indices into nested prefixes and adding a reconstruction loss for each prefix \cite{bussmann2025matryoshka}. To state the objective once for both SAEs and transcoders, let $p_1 < \cdots < p_G = m$ be the prefix widths, let $t$ denote the reconstruction target, and let $z$ be the sparse latent vector. Here $t=x$ for an SAE and $t=y$ for a transcoder. In both cases, $z$ is produced once by encoding the source activation and applying the activation function, and each prefix masks this same latent vector to its first $p_i$ coordinates. Prefix $i$ reconstructs
\[
\hat t^{(i)}
=
z_{1:p_i}W_{\mathrm{dec},1:p_i} + b_{\mathrm{dec}},
\]
where $W_{\mathrm{dec},1:p_i}$ denotes the first $p_i$ decoder rows. The nested reconstruction term is
\[
\mathcal{L}_{\mathrm{mat}}
=
\sum_{i=1}^{G}
\mathbb{E}
\left[
\|t - \hat t^{(i)}\|_2^2
\right].
\]
Architecture-specific sparsity or auxiliary terms may be added on top of this reconstruction term. Earlier groups therefore receive gradient from more reconstruction terms than later groups, but what they are pressured to represent depends on the target space.

\subsection{Feature absorption}
\label{sec:background:absorption}

Feature absorption is a failure mode of sparse dictionary learning under hierarchical features, where a child concept implies a parent \cite{chanin2024absorption}. The sparsity objective rewards merging part of the parent direction into a typically token-aligned child latent instead of firing both. The symptom is a parent latent that fires reliably on most positives but quietly fails on a subset, with the absorbing latents showing small but positive alignment with the parent probe direction. Chanin et al.\ instantiate the diagnostic on first-letter classification with a binary criterion we report as full absorption. SAEBench broadens this to all model layers and introduces a projection-based score, fractional absorption, that captures partial absorption and cases where multiple latents share responsibility \cite{karvonen2025saebench}.

\section{Method}
\label{sec:method}

We train MLP transcoders on Gemma-2-2B \cite{gemma2024gemma2} through TransformerLens \cite{nanda2022transformerlens}. The encoder reads the MLP input after the pre-MLP RMSNorm and the decoder reconstructs the MLP output, following the transcoder hook configuration of Dunefsky et al.\ \cite{dunefsky2024transcoders} and the Gemma Scope transcoder release \cite{lieberum2024gemmascope}. The remaining training hyperparameters are shared across all five architectures.

\subsection{Training setup}
\label{sec:method:training}

We train on five layers $\{0, 6, 12, 18, 24\}$ to span early, middle, and late MLPs. The main grid uses dictionary width $m = 16{,}384$ and a 500M-token training budget from The Pile \cite{gao2020pile}. The optimizer, learning-rate schedule, decoder unit-norm constraint, and radial gradient projection follow the Gemma Scope SAE recipe directly \cite{lieberum2024gemmascope}. Specifically, we use Adam \cite{kingma2015adam} with $\beta_1 = 0$, $\beta_2 = 0.999$, learning rate $7 \times 10^{-5}$, and a cosine warmup from $0.1\eta$ to $\eta$ over the first 1000 steps. Two transcoder-specific design choices also follow Gemma Scope, namely no $W_{\mathrm{enc}} = W_{\mathrm{dec}}^\top$ initialization and no pre-encoder bias subtraction. Both deviations from the standard SAE recipe reflect the fact that the transcoder source and target spaces are different.

The layer-specific sparsity targets $L_0 \in \{115, 95, 111, 99, 96\}$ for layers $\{0, 6, 12, 18, 24\}$ each match the realized average $L_0$ of a publicly released Gemma Scope JumpReLU transcoder checkpoint at width $16{,}384$ \cite{lieberum2024gemmascope}. We pick the lowest-sparsity checkpoint at or above $L_0 \approx 95$ for each layer, so the targets are reproducible from the public release and sit inside the SAEBench analysis band $L_0 \in [40, 200]$ \cite{karvonen2025saebench}.

We deliberately share one training recipe across all five architectures instead of tuning per architecture, so that differences in the reported metrics reflect the architecture rather than training choices. This follows the matched-training setup used in SAEBench \cite{karvonen2025saebench} and Bussmann et al.\ \cite{bussmann2025matryoshka}.

\subsection{Architectures and sparsity matching}
\label{sec:method:architectures}

The compared architectures are Matryoshka \cite{bussmann2025matryoshka}, TopK \cite{makhzani2014ksparse,gao2024scaling}, BatchTopK \cite{bussmann2024batchtopk}, JumpReLU \cite{rajamanoharan2024jumprelu}, and ReLU \cite{cunningham2023sparse}. We match the average sparsity $L_0 = \mathbb{E}\|z\|_0$ at training time. TopK, BatchTopK, and Matryoshka match the layer-specific targets directly through $k$. ReLU and JumpReLU lack direct hard-$L_0$ control, so we tune their sparsity penalties to land near the same operating points (an activation $L_1$ coefficient for ReLU, and the $L_0$ penalty coefficient for JumpReLU). Results report both train and eval $L_0$.

The main Matryoshka run uses five groups with cumulative prefixes $(m/16, m/8, m/4, m/2, m)$, i.e.\ $(1024, 2048, 4096, 8192, 16{,}384)$ at $m = 16{,}384$. This same dyadic structure appears in Bussmann et al.'s sub-SAE analysis \cite{bussmann2025matryoshka}. Their main Gemma-2-2B reference implementation uses different cumulative ratios $(1/32, 3/32, 7/32, 15/32, 1)$, which we adopt as an alternative in our prefix ratio sensitivity check (Appendix~\ref{app:config_sensitivity}). Other prefix structures may work as well or better. The Matryoshka transcoder uses BatchTopK as its activation function and selects the top activations globally across all five groups, so the sparsity selection mechanism is shared with the BatchTopK baseline.

We enable the AuxK loss \cite{gao2024scaling} with coefficient $\alpha = 1/32$ across all five architectures. The auxiliary budget is $8 \times k$, where $k$ is the per-token sparsity parameter, and is fixed at $512$ for ReLU and JumpReLU. We deliberately diverge from the original recipes here. ReLU SAEs with $L_1$ penalty typically rely on resampling \cite{bricken2023monosemantic} or ghost grads \cite{jermyn2024ghostgrads}, and JumpReLU uses no auxiliary loss \cite{rajamanoharan2024jumprelu}. We share the auxiliary mechanism across architectures to keep dead-feature handling consistent. ReLU and JumpReLU are baselines for this comparison, not reproductions of the original training procedures from their respective papers. Full training details are in Appendix~\ref{app:implementation}.

\subsection{Evaluation: adapting SAEBench to transcoders}
\label{sec:method:evaluation}

SAEBench was initially designed for SAEs, where the encoder and the decoder work on the same site \cite{karvonen2025saebench}. Transcoders remain outside this scope because their encoder reads MLP-input and decoder predicts MLP-output \cite{dunefsky2024transcoders}. Our evaluation tracks both hook points explicitly. We use FVU for target-space reconstruction and adapt SAEBench's absorption \cite{chanin2024absorption}, sparse probing \cite{gurnee2023sparseprobing,kantamneni2025sparseprobing}, SCR \cite{karvonen2024targetedconcept}, AutoInterp \cite{bills2023language,paulo2024autointerp}, and RAVEL \cite{huang2024ravel} to our two-hook setting.

The two-hook split matters most for absorption. In an SAE, the probe direction and the decoder rows live in the same activation space. In a transcoder, the decoder rows live in MLP-output space, so probe directions used for decoder comparison must be represented there. Full absorption is our primary absorption metric because we care about whether the main first-letter latents fire reliably. We also report fractional absorption following SAEBench's absorption score. Among inputs that satisfy the absorption criteria, fractional absorption measures the share of the feature representation accounted for by absorbing latents rather than the main feature-split latents \cite{karvonen2025saebench}. General metric conventions are in Appendix~\ref{app:saebench}, and the absorption protocol and thresholds are in Appendix~\ref{app:absorption_protocol}.

\section{Results}
\label{sec:results}

We anchor the comparison on two diagnostics. Full absorption tests whether the main first-letter latent fires reliably on positives, and first-letter F1@1 tests whether any latent functions as a clean classifier. Because the two are nearly uncorrelated across the 25 architecture-by-layer cells ($r = 0.011$, Table~\ref{tab:metric_corr}), we treat agreement between them as independent evidence.

\subsection{Multi-architecture comparison}
\label{sec:results:five_arch}

Across the five layers, BatchTopK has lower mean FVU, lower mean full absorption, and higher SCR@20 than Matryoshka (Table~\ref{tab:main_means}). Of the metrics in Table~\ref{tab:main_means}, Matryoshka leads BatchTopK only on fractional absorption, which we return to in \S\ref{sec:results:mat_vs_batchtopk}.

\begin{figure}[t]
\centering
\includegraphics[width=0.96\linewidth]{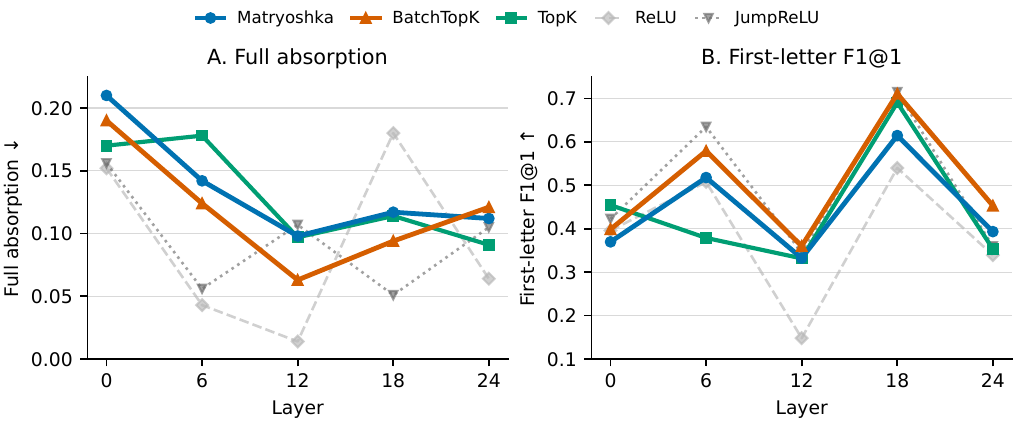}
\caption{Per-layer full absorption (A, lower is better) and first-letter F1@1 (B, higher is better). BatchTopK has lower full absorption than Matryoshka at 4 of 5 layers and higher first-letter F1@1 at 5 of 5 layers. ReLU and JumpReLU are shown muted as context. The two metrics are nearly uncorrelated across the 25 architecture-by-layer cells ($r=0.011$, Table~\ref{tab:metric_corr}). Per-layer values are in Appendix~\ref{app:full_results}.}
\label{fig:main_layer_metrics}
\end{figure}

ReLU has the lowest mean full absorption ($0.091$), but it also has the worst FVU ($0.308$), the weakest letter diagnostics, the largest evaluation $L_0$ drift, and the largest layer-to-layer swings in absorption (Figure~\ref{fig:main_layer_metrics}A), so we attribute its low absorption to sparsity instability rather than feature quality. Matryoshka and BatchTopK have nearly identical evaluation $L_0$ drift ($+7.55$ vs.\ $+7.84$ active latents on average), so the gap between them is not driven by drift (Appendix~\ref{app:l0_verification}).

\begin{table*}[t]
\centering
\scriptsize
\caption{Mean results across the five layers ($m=16{,}384$, Gemma-2-2B). Arrows indicate metric direction. The central comparison is Matryoshka vs.\ BatchTopK. The remaining architectures are shown as context.}
\label{tab:main_means}
\begingroup
\setlength{\tabcolsep}{4pt}
\begin{tabular}{lccccccc}
\toprule
Arch. & FVU $\downarrow$ & Full abs. $\downarrow$ & Frac. abs. $\downarrow$ & First-letter F1@1 $\uparrow$ & AutoInterp $\uparrow$ & Sparse probing $\uparrow$ & SCR@20 $\uparrow$ \\
\midrule
Matryoshka & 0.2533 & 0.1358 & 0.0680 & 0.4455 & 0.7635 & 0.7580 & 0.1521 \\
TopK       & 0.2468 & 0.1300 & \textbf{0.0564} & 0.4417 & 0.7688 & 0.7412 & 0.1355 \\
BatchTopK  & \textbf{0.2373} & 0.1184 & 0.0825 & \textbf{0.5002} & \textbf{0.7689} & 0.7593 & \textbf{0.2017} \\
ReLU       & 0.3083 & \textbf{0.0906} & 0.0684 & 0.3861 & 0.7231 & 0.7696 & 0.1447 \\
JumpReLU   & 0.2867 & 0.0949 & 0.0746 & 0.4953 & 0.7558 & \textbf{0.7708} & 0.1467 \\
\bottomrule
\end{tabular}
\endgroup
\end{table*}

Per layer (Figure~\ref{fig:main_layer_metrics}), BatchTopK has lower full absorption than Matryoshka at 4 of 5 layers and higher first-letter F1@1 at 5 of 5, and since the two metrics are nearly uncorrelated, we read this agreement as evidence that BatchTopK has both more reliable parent latents and better-defined ones. JumpReLU exceeds BatchTopK on first-letter F1@1 at 3 of 5 layers, with only a narrow edge at L18, so we do not claim that BatchTopK dominates universally. Matryoshka, however, does not exceed the strongest flat baseline on either dimension of letter-feature quality.

\subsection{Full vs.\ fractional absorption}
\label{sec:results:mat_vs_batchtopk}

We focus the rest of the analysis on Matryoshka vs.\ BatchTopK. Because the two share the BatchTopK activation function (\S\ref{sec:method:architectures}), the comparison isolates the Matryoshka objective, and BatchTopK is also the strongest flat baseline on the absorption metrics. We treat full absorption as the primary metric. Chanin et al.\ argue that requiring the main latent to be fully turned off, as this metric does, is preferable when the question is whether absorption affects a latent's ability to act as a classifier \cite[App.~A.13]{chanin2024absorption}, which is the parent-latent reliability that Matryoshka training is meant to protect, and the Matryoshka SAE advantage we test was reported on this criterion ($0.05$ against $0.49$ for BatchTopK SAEs \cite{bussmann2025matryoshka}). We keep fractional absorption in every table because the split between the two metrics is itself informative.

Matryoshka loses \emph{full} absorption on 4 of 5 layers and wins \emph{fractional} absorption on 4 of 5 layers (Table~\ref{tab:main_means}, per-layer detail in Appendix~\ref{app:full_results}). Matryoshka is therefore not simply worse, since it distributes letter signal differently, but it fails the binary test of whether one parent latent fires reliably. We expect this asymmetry under hierarchy misalignment, since once the reconstruction target switches from $x \to x$ in an SAE to $x \to y$ in a transcoder, the prefix can retain letter signal across several directions that help predict the MLP output without the loss rewarding its consolidation into one parent latent. We return to this split, with supporting diagnostics, in \S\ref{sec:mechanism:group_covariance}.

\subsection{Robustness}
\label{sec:results:robustness}

We run four scope checks on the 16k Matryoshka vs.\ BatchTopK ordering, covering seeds, dictionary width, the prefix-ratio schedule, and a different base model.

\paragraph{Seeds.}
We re-run layers 6, 12, and 18 at seeds 50 and 51, which gives nine matched pairs (Appendix~\ref{app:seed_check}). BatchTopK has lower full absorption in 7 of them, the other 2 lie within $0.005$, and the mean gap is $+0.013$. At layer 12, keeping the seed-51 initialization but switching to the seed-50 data order moves the gap from $+0.0234$ to $-0.0001$, so data order matters on the same scale as initialization. These gaps are about the size of run-to-run variation, and we do not claim a reliable BatchTopK advantage. What we see in every pair is the absence of a Matryoshka advantage of the size seen in SAEs, where at layer 12 Matryoshka lowers full absorption from $0.0272$ to $0.0164$ (Table~\ref{tab:sae_bridge_controls}).

\paragraph{Dictionary width.}
When we sweep $m \in \{8{,}192,\;16{,}384,\;32{,}768\}$ at layers 6, 12, and 18, BatchTopK stays ahead on full absorption at 7 of 9 cells (Appendix~\ref{app:width_sweep}). The exceptions are a near-tie at layer 6 / 32k ($0.163$ vs.\ $0.164$) and a reversal at layer 12 / 32k. The reversal is driven by BatchTopK degrading from $0.063$ to $0.174$ between 16k and 32k at layer 12, while Matryoshka changes from $0.098$ to $0.134$ over the same range. At layer 18, BatchTopK leads at every width. Fractional absorption is mixed, with Matryoshka winning 4 of 9 cells, repeating the asymmetry of \S\ref{sec:results:mat_vs_batchtopk}. Two more seeds of the layer-12 32k pair show that the reversal depends on the seed, with BatchTopK ranging from $0.112$ to $0.174$ against $0.116$ to $0.134$ for Matryoshka, so we leave open how absorption in transcoders changes with width.

\paragraph{Prefix ratios.}
When we replace the dyadic Matryoshka schedule with the reference prefix ratios of Bussmann et al.~\cite{bussmann2025matryoshka}, Matryoshka absorption improves on the two tested layers but the expected advantage over BatchTopK does not cleanly return (Appendix~\ref{app:config_sensitivity}), so we treat prefix ratios as a real training sensitivity but not a sufficient explanation for the absorption gap.

\paragraph{Llama-3.1-8B.}
A 32k check on Llama-3.1-8B, which matches the Gemma ratio of dictionary width to model width but has a smaller fraction of latents active per token, gives Matryoshka slightly lower FVU at all three tested layers and BatchTopK lower full and fractional absorption on the two layers where the letter probes pass the evaluator threshold (Appendix~\ref{app:llama31_8b_check}). We read it as directional evidence that the 16k Gemma ordering reproduces in another model, while the 32k Gemma reversal does not.

\section{Mechanism: hierarchy misalignment}
\label{sec:mechanism}

Consider the parent feature \emph{starts with S}. In an MLP-input SAE on Gemma-2-2B this is a clean direction with a single latent firing reliably across S-tokens. In an MLP transcoder on the same activations, the same parent must help predict what the MLP does with each S-token, and S-tokens that begin names, verbs, and common words are written into different output directions. By \emph{hierarchy misalignment}, we mean that the prefix objective promotes early latents aligned to target reconstruction, whereas the absorption benchmark rewards reliable parent latents.

\begin{figure}[t]
\centering
\includegraphics[width=0.98\linewidth]{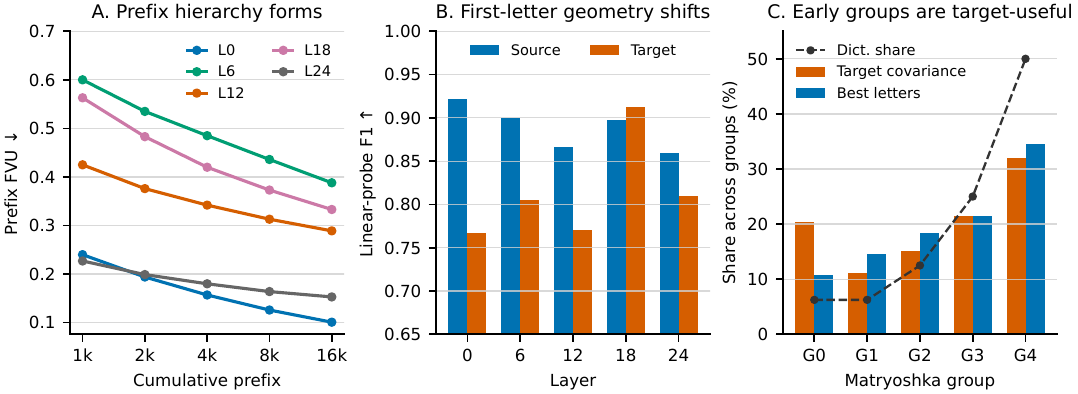}
\caption{Mechanism diagnostics for hierarchy misalignment. (A) Matryoshka prefixes improve reconstruction on every layer, so the hierarchy forms. (B) Letter structure is generally weaker or shifted in the target MLP-output space than in the source MLP-input space. (C) Early groups carry target covariance well above their dictionary share. One-feature letter detectors are also somewhat early-enriched, but much less concentrated in Group 0 than target covariance. Exact values are reported in Appendix~\ref{app:mechanism_tables}.}
\label{fig:mechanism_diagnostics}
\end{figure}

We first confirm that the hierarchy forms, since prefix FVU drops monotonically as later groups are added on every layer (Figure~\ref{fig:mechanism_diagnostics}A, Appendix~\ref{app:mechanism_tables}), with the smallest late-prefix gains at layer 24 and no dead late prefix at any layer. The open question is what the hierarchy organizes, and the rest of this section tests our hypothesis through the single-latent prediction (\S\ref{sec:mechanism:target_covariance}), an SAE control that isolates the cross-space map (\S\ref{sec:mechanism:sae_control}), per-group geometry (\S\ref{sec:mechanism:source_target}, \S\ref{sec:mechanism:group_covariance}), three interventions on the predicted mechanism (\S\ref{sec:mechanism:interventions}), and a constructive test that adds source reconstruction to the prefix loss (\S\ref{sec:mechanism:joint}).

\subsection{Prefix objectives select target-covariant features}
\label{sec:mechanism:target_covariance}

Fix a centered residual $r = t - \bar{t}$, with $t = x$ for an SAE and $t = y$ for a transcoder, and a non-negative latent activation $a_i(x)$. Fitting a single decoder direction $d_i$ by least squares,
\[
\min_{d_i}\,\mathbb{E}\!\left[\|r - a_i(x)\,d_i\|_2^2\right],
\]
gives $d_i^\star = \mathbb{E}[a_i r] / \mathbb{E}[a_i^2]$ and an MSE reduction
\begin{equation}
\Delta_i = \frac{\|\mathbb{E}[a_i r]\|_2^2}{\mathbb{E}[a_i^2]}.
\label{eq:target_covariance}
\end{equation}
A reconstruction objective therefore rewards covariance with the target residual. For prefix order, this makes target-covariant directions disproportionately valuable early, since a Group-0 latent contributes to all $G$ prefix losses while a Group-$(G{-}1)$ latent contributes to one. With $r = x - \bar{x}$ (SAE), broad source-space parents are rewarded because they reconstruct the same space they live in, whereas with $r = y - \bar{y}$ (transcoder) a source-space parent is rewarded only if it also predicts a coherent MLP-output direction. We use this single-latent calculation only to identify which directions the loss favors, since on its own it does not derive the trained latent ordering.

\subsection{SAE bridge controls}
\label{sec:mechanism:sae_control}

The cleanest test of \S\ref{sec:mechanism:target_covariance} swaps the reconstruction target and holds everything else fixed, so we train layer-12 SAEs with the same setup, width, seed, sparsity, and evaluator code as the main transcoder, across three reconstruction targets. The first is source-space identity $x \to x$ at \texttt{ln2.hook\_normalized}, the second is target-space identity $y \to y$ at \texttt{hook\_mlp\_out}, and the third is the $x \to y$ transcoder.

\begin{table}[t]
\centering
\small
\caption{Layer-12 bridge controls. Lower is better for FVU and absorption. Higher is better for first-letter F1@1.}
\label{tab:sae_bridge_controls}
\begin{tabular}{llcccc}
\toprule
\multicolumn{1}{c}{Map} & Architecture & FVU $\downarrow$ & Full abs. $\downarrow$ & Frac.\ abs. $\downarrow$ & \shortstack{First-letter\\F1@1 $\uparrow$} \\
\midrule
$x \to x$ SAE & BatchTopK  & 0.2122 & 0.0272 & 0.0683 & \textbf{0.7052} \\
              & Matryoshka & 0.2277 & \textbf{0.0164} & \textbf{0.0451} & 0.6273 \\
\midrule
$y \to y$ SAE & BatchTopK  & 0.2611 & 0.1099 & 0.0560 & 0.1193 \\
              & Matryoshka & 0.2727 & \textbf{0.1032} & \textbf{0.0499} & \textbf{0.1284} \\
\midrule
$x \to y$ TC  & BatchTopK  & 0.2768 & \textbf{0.0628} & \textbf{0.0139} & \textbf{0.3601} \\
              & Matryoshka & 0.2912 & 0.0983 & 0.0281 & 0.3323 \\
\bottomrule
\end{tabular}
\end{table}

In the source-space SAE, Matryoshka beats BatchTopK on full absorption by 40\% relative and on fractional absorption by 34\% relative, so we recover the Matryoshka SAE advantage \cite{bussmann2025matryoshka,karvonen2025saebench} with the same setup, even though Matryoshka has lower first-letter F1@1 here. In the target-space SAE, Matryoshka retains a small edge ($0.1032$ vs.\ $0.1099$), so MLP-output space alone does not break the protection. First-letter F1@1 collapses to about $0.12$ for both target-space rows, which confirms that letters are genuinely harder to detect in target space than in source space. We see the ordering flip only on the $x \to y$ map, so we attribute the failure to the cross-space map itself rather than to the evaluator or to target-space geometry alone.

\subsection{Source and target spaces have different letter geometry}
\label{sec:mechanism:source_target}

If the cross-space map is what breaks the protection, source and target geometry should disagree about letter structure, and we find that they do (Figure~\ref{fig:mechanism_diagnostics}B), with the F1 of linear probes \cite{alain2017probes} higher on the source hook than on the target hook on four of five layers. The target-to-source mean-shift ratio $\rho_\ell$ matters separately, since absorption is detected through latents other than the main ones that carry the parent probe direction in target space. A weaker or displaced mean shift in $y$ means a clean source parent need not have a clean target counterpart. Layers 6 and 12 are unambiguous, with higher source F1 and $\rho_\ell < 1$ for every letter. Layer 18 is a partial counterexample with slightly higher target F1, although most of its $\rho_\ell$ are still below one, so we do not claim that letter structure is cleaner in source space at every layer.

\subsection{Early groups concentrate target covariance}
\label{sec:mechanism:group_covariance}

We also test the prediction of \S\ref{sec:mechanism:target_covariance} at the group level, where early groups should over-represent target covariance more than they over-represent clean letter detectors. We find that Group 0, which occupies 6.25\% of the dictionary, carries $3.25\times$ its share of target covariance, but only $1.72\times$ its share of best one-feature letter detectors (Figure~\ref{fig:mechanism_diagnostics}, with exact values in Appendix~\ref{app:mechanism_tables}). Group 1 has \emph{more} best-letter enrichment ($2.34\times$) than Group 0 despite lower target covariance. Layer 12 shows this most clearly, since its Group 0 carries non-trivial target covariance but none of the 26 best one-feature letter detectors, most of which sit in Group 4.

Early groups are not dead and do contain some clean letter features, but target covariance concentrates in the earliest prefix much more than parent-feature detectability does. This pattern matches the split between full and fractional absorption in \S\ref{sec:results:mat_vs_batchtopk}, since a hierarchy that spreads letter signal across several directions that help predict the MLP output fails the test of whether one parent latent fires reliably (full absorption) while reducing the share of probe direction collectively reassigned (fractional absorption).

\subsection{Interventions on the predicted mechanism}
\label{sec:mechanism:interventions}

We test three interventions at layer 12 (Table~\ref{tab:interventions_l12} in Appendix~\ref{app:interventions}). If hierarchy misalignment is the cause, changing how latents are routed to groups should not close the gap, fixing the target dictionary to a separately trained $y$-space SAE should show how much letter information the target space carries on its own, and removing the linearly $x$-predictable component of $y$ should weaken the first-letter signal the dictionary sees during training.

Groupwise BatchTopK routing narrows full absorption from $0.0983$ to $0.0846$, against $0.0628$ for flat BatchTopK, so capacity allocation contributes but does not account for the gap. In the frozen-decoder bridge we fix $D_y, b_y$ to a separately trained $y \to y$ Matryoshka SAE and train only the predictor $h(x)$, which lowers full absorption to $0.0606$ but drops first-letter F1@1 to $0.1536$, close to that SAE's $0.1284$ (Table~\ref{tab:sae_bridge_controls}). For the skip-residual variant we adapt the affine skip of Paulo et al.\ \cite{paulo2025transcodersbeat}, fitting a frozen ridge skip $\hat y_{\text{skip}} = xA + c$ and training the Matryoshka dictionary on $y - \hat y_{\text{skip}}$, which leaves full absorption almost unchanged ($0.0965$) and again drops F1@1, to $0.1654$.

Fixing the decoder and removing the linear component are structurally different interventions, yet both collapse F1@1 from the ordinary transcoder's $0.33$ to roughly $0.15$--$0.17$, near the $y$-space SAE level, so we read the transcoder's first-letter features as built jointly from training the decoder and the linearly $x$-predictable part of $y$ rather than inherited from the target space. Neither intervention recovers the Matryoshka SAE absorption advantage, and their fractional absorption gains coincide with the F1@1 collapse, which raises the question of how much of those gains is metric-driven (Appendix~\ref{app:interventions}). The interventions rule out capacity allocation and a fixed target dictionary as explanations, which leaves the geometric account that \S\ref{sec:mechanism:joint} tests directly.

\subsection{Adding source reconstruction to the prefix loss}
\label{sec:mechanism:joint}

The interventions in \S\ref{sec:mechanism:interventions} each remove something from the transcoder, and none of them lowers absorption without also losing F1@1. We run the converse test and change only what the loss pays for, adding a source decoder $(D_x, b_x)$ that reads the same latents and adds a source term to every prefix loss,
\begin{equation}
\mathcal{L} = \sum_{i} \mathbb{E}\,\|y - \hat{y}^{(i)}\|_2^2 \;+\; w\lambda \sum_{i} \mathbb{E}\,\|x - \hat{x}^{(i)}\|_2^2,
\label{eq:joint_loss}
\end{equation}
with $\lambda = \mathrm{Var}(y)/\mathrm{Var}(x)$, and we discard $D_x$ after training so that every metric still reads the $y$ path (Appendix~\ref{app:joint_xy}). The single-latent reward in Eq.~\eqref{eq:target_covariance} then becomes $\Delta_i^{y} + w\lambda\,\Delta_i^{x}$, which makes two predictions. Absorption should fall in flat and Matryoshka transcoders alike, most where source and target letter geometry diverge (\S\ref{sec:mechanism:source_target}), and Matryoshka should gain more, since its early groups count in every prefix loss. We train flat BatchTopK with the same term to test both.

We find that the first prediction holds (Table~\ref{tab:joint_xy}). At $w=1$, full absorption at layers 6 and 12 falls by a factor of 8 to 15 in Matryoshka and 5 to 17 in BatchTopK and ends below the $x \to x$ Matryoshka SAE at layer 12 ($0.0164$). Unlike in \S\ref{sec:mechanism:interventions}, letter features improve rather than collapse, with layer-12 F1@1 roughly doubling to between $0.61$ and $0.73$, close to the SAE values of $0.63$ and $0.71$. The drop also grows with the weight ($0.0983$, $0.0179$, and $0.0064$ at $w = 0$, $0.5$, and $1$) and is small at layer 18 ($0.1170$ to $0.1012$), where letter structure is about as clean in the MLP output as in its input. We read this as evidence that the reconstruction target sets how much absorption a transcoder shows.

The second prediction is not supported. Matryoshka ends lower at seed 49 ($0.0064$ vs.\ $0.0116$), but BatchTopK ends lower at seed 50 ($0.0119$ vs.\ $0.0142$) and at layer 6 ($0.0074$ vs.\ $0.0112$). At this level the test also has little resolution, since an advantage of the relative size seen in SAEs ($40\%$ at layer 12) would amount to about $0.005$, less than the $0.008$ between our two Matryoshka seeds. The source term, rather than the nesting, is therefore what brings back a reliable parent latent, and our runs cannot tell whether nesting adds a small advantage once the loss pays for one. Given a $y$-FVU cost of 9 to 15\% and fractional absorption that does not follow full absorption (Appendix~\ref{app:joint_xy}), we present the joint loss as a test of the mechanism rather than as a training method.

\begin{table}[t]
\centering
\small
\caption{Joint source and target prefix loss (Eq.~\ref{eq:joint_loss}). Each cell gives the plain transcoder value, then the value with the source term. Seed 49 and $w=1$ unless noted. Lower is better for absorption and $y$-FVU, and higher is better for F1@1. Eval $L_0$ and dead latents are in Appendix~\ref{app:joint_xy}.}
\label{tab:joint_xy}
\setlength{\tabcolsep}{3.5pt}
\begin{tabular}{llcccc}
\toprule
Architecture & Run & Full abs.\ $\downarrow$ & Frac.\ abs.\ $\downarrow$ & F1@1 $\uparrow$ & $y$-FVU $\downarrow$ \\
\midrule
Matryoshka & L6           & 0.1420 $\to$ 0.0112 & 0.0343 $\to$ 0.0001 & 0.5178 $\to$ 0.6323 & 0.3885 $\to$ 0.4265 \\
           & L12          & 0.0983 $\to$ 0.0064 & 0.0281 $\to$ 0.0005 & 0.3323 $\to$ 0.6431 & 0.2912 $\to$ 0.3291 \\
           & L12, seed 50 & 0.1092 $\to$ 0.0142 & 0.0269 $\to$ 0.0278 & 0.2892 $\to$ 0.6095 & 0.2916 $\to$ 0.3287 \\
           & L12, $w=0.5$ & 0.0983 $\to$ 0.0179 & 0.0281 $\to$ 0.0974 & 0.3323 $\to$ 0.6729 & 0.2912 $\to$ 0.3080 \\
           & L18          & 0.1170 $\to$ 0.1012 & 0.0710 $\to$ 0.1790 & 0.6144 $\to$ 0.6553 & 0.3347 $\to$ 0.3807 \\
\midrule
BatchTopK  & L6           & 0.1245 $\to$ 0.0074  & 0.0431 $\to$ 0.0144  & 0.5789 $\to$ 0.7053  & 0.3677 $\to$ 0.4018 \\
           & L12          & 0.0628 $\to$ 0.0116 & 0.0139 $\to$ 0.0004 & 0.3601 $\to$ 0.7347 & 0.2768 $\to$ 0.3191 \\
           & L12, seed 50 & 0.1046 $\to$ 0.0119  & 0.0210 $\to$ 0.0015  & 0.3111 $\to$ 0.7323  & 0.2784 $\to$ 0.3189 \\
\bottomrule
\end{tabular}
\end{table}

\section{Limitations}
\label{sec:limitations}

Our empirical claim is conditional on one model (Gemma-2-2B), one dictionary width (16k), and one training setup. Our width sweep shows that the result is not monotone in dictionary width, since the layer-12 full-absorption ordering reverses at 32k in two of three seeds (Appendix~\ref{app:width_sweep}) and the layer-6 32k row is a near-tie. Our seed check covers three runs at each of three layers and is not a significance claim, the prefix-ratio ablation covers two layers, and the Llama-3.1-8B check is a different model with a smaller fraction of latents active per token. We chose Gemma-2-2B because the first-letter benchmark was developed on it \cite{chanin2024absorption}, the Matryoshka SAE advantage was established on it by two independent evaluations \cite{bussmann2025matryoshka,karvonen2025saebench}, and Gemma Scope documents an open transcoder recipe at this scale \cite{lieberum2024gemmascope}, whereas smaller models may not represent spelling well enough for a reliable absorption comparison \cite{karvonen2025saebench}. A controlled study across larger models would test how far the result generalizes. Because sparse dictionaries can vary across seeds \cite{paulo2025differentfeatures}, we scope the result to the 16k setting and do not claim that BatchTopK dominates Matryoshka universally.

Our constructive test in \S\ref{sec:mechanism:joint} supports the mechanism more strongly for the level of absorption than for the difference between architectures. Adding source reconstruction lowers absorption in Matryoshka and BatchTopK transcoders alike, so the target geometry matters, but the test does not restore a consistent Matryoshka advantage, and we cannot yet say whether nested prefixes amplify hierarchy misalignment or only inherit it from the target. Our BatchTopK control covers two layers, and we have not yet tested an auxiliary target other than the source, nor trained $x \to x$ SAE references at layers 6 and 18 (Appendix~\ref{app:joint_xy}).

First-letter absorption is the right benchmark for this question because the Matryoshka SAE result was established on it \cite{bussmann2025matryoshka,karvonen2025saebench}, but it is not a complete measure of interpretability. Absorption can so far be measured only for first-letter features, since the benchmark needs a feature family whose parent-child structure is known in advance \cite{chanin2024absorption,karvonen2025saebench}, so whether the same pattern extends beyond the linear features the benchmark probes \cite{park2024linear} to non-linear, multi-dimensional, and circuit-level features is open \cite{engels2025multidim,ameisen2025circuit,lindsey2025biology}. We see building a circuit-level or multi-dimensional absorption benchmark as the most important future work for this question. Concurrent work by Tang et al.~\cite{tang2025matryoshka} applies a Matryoshka transcoder to an external classifier in generative vision models, and whether hierarchy misalignment surfaces in that setting is a separate question.

\section{Conclusion}
\label{sec:conclusion}

Matryoshka SAEs are the one architecture in SAEBench whose absorption barely degrades with width \cite{karvonen2025saebench}. We asked whether that protection survives the move from input reconstruction to MLP-output prediction. We find that on Gemma-2-2B at 16k width, under a matched recipe, it does not. BatchTopK reconstructs better and has higher first-letter F1@1 at most layers, and its lower full absorption is about the size of run-to-run variation, but none of our nine seed and layer pairs shows a Matryoshka advantage of the size seen in SAEs. The Matryoshka SAE advantage reappears the moment we remove the cross-space map and reconstruct the input with the same setup, while the matched $y \to y$ SAE retains only a small Matryoshka edge. The hierarchy still forms, with prefix FVU dropping monotonically as later groups are added on every layer, but it organizes a different quantity from the one absorption rewards.

We trace this failure to geometry, since a prefix loss rewards covariance with the reconstruction target. For an SAE that target is the source activation, so the prefix is rewarded for the broad parent features the absorption benchmark tests, whereas for a transcoder it is the MLP output, where S-tokens that begin names, verbs, and common words land in different directions. Fixing the target dictionary or removing the linearly $x$-predictable part of $y$ collapses first-letter F1@1 without recovering the Matryoshka SAE advantage, while adding source reconstruction to the loss lowers absorption and raises F1@1 in Matryoshka and BatchTopK transcoders alike, so we conclude that the target geometry sets how much absorption a transcoder shows, although Matryoshka does not regain the advantage it has in SAEs.

Our results suggest that nested-prefix objectives do not import interpretability properties for free, since a prefix selects for whatever the loss treats as useful early and what counts as useful depends on the target, just as changing an SAE's training objective from local reconstruction to downstream loss changes which features it learns \cite{braun2024e2e}. Whether the hierarchy forms is only the first question, and the harder one, for transcoders and for any sparse dictionary that maps between activation spaces, is which target geometry the prefix objective selects.

\begin{ack}
Quoc Dat Ngo is supported by the Adelaide University Research Scholarship (AURS), and this work received no other funding. The authors declare no competing interests.
\end{ack}

\appendix
\raggedbottom

\section{Training and reproducibility}
\label{app:implementation}

The controlled grid freezes the base language model and trains only the sparse-dictionary parameters. We refer to the training recipe as \defaulttwo{} throughout the appendix. It uses seed $49$, the configuration of Table~\ref{tab:main_cfg}, and the shared sparsity, threshold, and logging settings of Table~\ref{tab:main_cfg_shared_details}. Our code, training launchers, and run configurations are available at \url{https://github.com/qdng0/matryoshka-transcoders}.

\subsection{Activation pipeline}

For layer $\ell$, the source hook is \texttt{blocks.<layer>.ln2.hook\_normalized} and the target hook is \texttt{blocks.<layer>.hook\_mlp\_out}. The encoder reads the source hook. Reconstructions, decoder directions, and target-space evaluations live at the target hook. Activations are collected with TransformerLens \texttt{run\_with\_cache} and the forward pass stops at layer $\ell+1$ once the target MLP output has been cached \citep{nanda2022transformerlens}.

The runs use \texttt{fold\_ln=True}, so the pre-MLP RMSNorm gain is folded into the model weights before activation collection. Text streams from \texttt{monology/pile-uncopyrighted} (\texttt{train} split) through the Hugging Face \texttt{datasets} library \citep{lhoest2021datasets} and is tokenized into fixed-length contexts of $1024$ with \texttt{prepend\_bos=False}. Token positions corresponding to BOS, EOS, and PAD are masked before activation pairs are stored.

Each language-model batch contains $4$ sequences of $1024$ tokens. Source and target activations are cached together, masked, flattened into token-activation rows, and accumulated in a rolling CPU buffer of $10$ batches. Training minibatches are then drawn from this buffer at a size of $4096$ token activations per optimizer step. The runs do not use a persistent on-disk activation cache.

For BatchTopK and Matryoshka, the training-time mask retains the largest activations across the minibatch. At evaluation time, a learned scalar threshold replaces the batch-level selection. The threshold is updated during training as an exponential moving average of the minimum positive retained activation with $\beta=0.99$. Train-time and eval-time $L_0$ can therefore differ even when the target $k$ is matched at training, and Appendix~\ref{app:l0_verification} reports both.

A budget of $5\!\times\!10^{8}$ token activations at $4096$ activations per step gives $T = 122{,}070$ optimizer steps. The optimizer is Adam ($\beta_1=0$, $\beta_2=0.999$), the learning rate is $7\!\times\!10^{-5}$, gradient clipping is at $1.0$, and the schedule is a cosine warmup from $0.1\eta$ to $\eta$ over the first $1000$ steps followed by a flat phase \citep{kingma2015adam}.

\subsection{Training configuration}
\label{app:training}

\begin{table}[H]
\centering
\small
\caption{Main \defaulttwo{} configuration.}
\label{tab:main_cfg}
\begin{tabular}{ll}
\toprule
Parameter & Value \\
\midrule
Seed & 49 \\
Base model & Gemma-2-2B \\
Activation width & 2304 \\
Number of MLP layers & 26 \\
Layers & 0, 6, 12, 18, 24 \\
Dictionary width & 16{,}384 \\
Matryoshka group sizes (additive) & $(1024, 1024, 2048, 4096, 8192)$ \\
Matryoshka cumulative prefixes & $(1024, 2048, 4096, 8192, 16{,}384)$ \\
Dataset & \texttt{monology/pile-uncopyrighted} \\
Dataset split & \texttt{train} (streaming) \\
Context length & 1024 \\
Model batch size (sequences) & 4 \\
Activation buffer batches & 10 \\
Train batch size (token activations) & 4096 \\
Training token budget & 500M \\
Optimization steps & 122{,}070 \\
Optimizer & Adam \\
Betas & $(0.0, 0.999)$ \\
Learning rate & $7\!\times\!10^{-5}$ \\
Scheduler & warmup-only \\
Warmup steps & 1000 \\
Warmup start ratio & 0.1 \\
Gradient clipping & 1.0 \\
Model dtype & float32 \\
Transcoder dtype & float32 \\
Buffer device & CPU \\
Activation cache size & 0 \\
Input/output scale & 1.0 / 1.0 \\
\bottomrule
\end{tabular}
\end{table}

\begin{table}[H]
\centering
\small
\caption{Shared sparsity, threshold, and logging settings for \defaulttwo{}. Architecture-specific tuned sparsity coefficients for ReLU and JumpReLU are listed in Table~\ref{tab:sparsity_coeffs}.}
\label{tab:main_cfg_shared_details}
\resizebox{\textwidth}{!}{
\begin{tabular}{ll}
\toprule
Setting & Value \\
\midrule
Special-token handling & \texttt{prepend\_bos=False}, BOS, EOS, PAD masked before buffering \\
Dead-after window (batches) & 1000 \\
Dead-feature threshold & $10^{-8}$ \\
Threshold EMA $\beta$ & 0.99 \\
Shared auxiliary penalty & $\alpha=1/32$ \\
Hard-sparse train mode & explicit TopK or global BatchTopK \\
Hard-sparse eval mode & threshold gating from learned scalar threshold \\
TopK, BatchTopK, and Matryoshka auxiliary budget & \texttt{top\_k\_aux} $= 8\,k$ \\
ReLU and JumpReLU auxiliary budget & \texttt{top\_k\_aux} $= 512$ \\
Layer-specific train $L_0$ for hard-sparse models & L0:115, L6:95, L12:111, L18:99, L24:96 \\
Performance logging frequency & 20{,}000 steps \\
Checkpoint frequency & 200{,}000 steps \\
Activation sample collection frequency & 80{,}000 steps \\
\bottomrule
\end{tabular}
}
\end{table}

\subsection{Compute and parameter counts}
\label{app:compute}

At Gemma-2-2B activation width $d=2304$ and dictionary width $m=16{,}384$, Matryoshka, TopK, BatchTopK, and ReLU each have $75{,}516{,}160$ trainable parameters. JumpReLU has $75{,}532{,}544$ trainable parameters at the same width because it adds one learned threshold per latent. Matryoshka has the same parameter count as flat BatchTopK because groups change which decoder rows are visible to each prefix loss without adding parameters.

Each main \defaulttwo{} run trains for $122{,}070$ optimizer steps on a single NVIDIA RTX 3090. The controlled grid contains $25$ runs ($5$ layers $\times$ $5$ architectures). The additional runs reported in this appendix are the layer-12 SAE bridge controls ($3$ maps $\times$ $2$ architectures), the layer-12 seed check ($2$ architectures $\times$ $2$ additional seeds), the width sweep ($3$ layers $\times$ $2$ additional widths $\times$ $2$ architectures), the prefix-ratio sensitivity ($2$ layers, Matryoshka only), and the Llama-3.1-8B check ($3$ layers $\times$ $2$ architectures). Completed training logs span $8.4$--$29.0$ hours per 500M-token Gemma run, with layer-12 SAE and frozen-decoder bridge runs near $26$--$29$ hours. Using logged elapsed times where present and nearest matching completed runs where only step counts are stored, we estimate a training budget of about $1.1\!\times\!10^{3}$ single-GPU hours for the $55$ runs listed above. Including the three layer-12 mechanism-intervention runs of Appendix~\ref{app:interventions} raises the estimate to about $1.2\!\times\!10^{3}$ single-GPU hours. The multi-seed, 32k-seed, and joint-loss checks add $22$ runs, namely seeds 50 and 51 at layers 6 and 18 with the layer-12 data-order control ($10$ runs), the layer-12 32k pair at seeds 50 and 51 ($4$ runs), and the joint-loss transcoders of Appendix~\ref{app:joint_xy} ($8$ runs), each trained on a single RTX 3090, RTX 4090, or RTX PRO 6000 GPU. Assuming per-run times similar to comparable completed runs, the total budget is roughly $1.7\!\times\!10^{3}$ single-GPU hours.

\subsection{Architecture-specific sparsity coefficients}
\label{app:sparsity_coeffs}

Hard-$L_0$ architectures (TopK, BatchTopK, Matryoshka) match the layer-specific targets directly through the per-token sparsity parameter $k$. ReLU and JumpReLU lack hard-$L_0$ control and use a tuned penalty per layer. The values below are copied from the final saved run configs: ReLU uses \texttt{act\_l1\_coef} and JumpReLU uses \texttt{act\_l0\_coef}.

\begin{table}[H]
\centering
\small
\caption{Tuned sparsity coefficients per layer for ReLU and JumpReLU. ReLU uses an $L_1$ activation penalty. JumpReLU uses the $L_0$ penalty term of Rajamanoharan et al.~\citep{rajamanoharan2024jumprelu}. Realized train and eval $L_0$ are reported in Table~\ref{tab:l0_verification}.}
\label{tab:sparsity_coeffs}
\begin{tabular}{lccccc}
\toprule
Layer & 0 & 6 & 12 & 18 & 24 \\
\midrule
ReLU $L_1$ coefficient        & $2.20{\times}10^{-4}$ & $7.00{\times}10^{-4}$ & $9.50{\times}10^{-4}$ & $1.50{\times}10^{-3}$ & $4.40{\times}10^{-3}$ \\
JumpReLU $L_0$ coefficient    & $1.30{\times}10^{-4}$ & $2.50{\times}10^{-4}$ & $3.90{\times}10^{-4}$ & $1.15{\times}10^{-3}$ & $5.60{\times}10^{-3}$ \\
\bottomrule
\end{tabular}
\end{table}

\section{Evaluation protocol}
\label{app:saebench}

\subsection{Adapting SAEBench to two hooks}

SAEBench assumes one activation space per dictionary, so the encoder reads from a hook and the decoder reconstructs the same hook \citep{karvonen2025saebench}. A transcoder has two hooks. Our adapter exposes the SAE-like \texttt{encode}, \texttt{decode}, and decoder-row interface but stores a source hook $x$ and a target hook $y$. Latent-activation metrics operate on $z=E(x)$. Reconstructions, decoder-row comparisons, residuals, and interventions live in target space.

\begin{table}[H]
\centering
\small
\caption{SAEBench metrics and the two-hook convention used for transcoders.}
\label{tab:saebench_adapter_summary}
\begin{tabular}{p{0.18\textwidth}p{0.72\textwidth}}
\toprule
Metric & Transcoder convention \\
\midrule
FVU & Encode the source and reconstruct the target. $\mathrm{FVU}=\mathbb{E}\|y-D(E(x))\|_2^2/\mathbb{E}\|y-\bar y\|_2^2$. \\
Sparse probing & Train probes on source-encoded latent activations $z=E(x)$. Decoder rows and target-space interventions are not used. \\
AutoInterp & Select top-activating and sampled examples using source-encoded latent activations. Generation and scoring follow SAEBench. \\
Absorption & Use source-encoded latents to select and test first-letter features. Train the ground-truth probe and compare decoder rows in target space. Full protocol in App.~\ref{app:absorption_protocol}. \\
SCR & Select features from source-encoded latents and patch the target-space residual into the target hook (App.~\ref{app:scr_residual}). \\
RAVEL & Score features from source-encoded latents and patch decoded target-hook MLP-output updates during intervention. Reported as a diagnostic only. \\
\bottomrule
\end{tabular}
\end{table}

\subsection{SCR target-space residual}
\label{app:scr_residual}

In an SAE, the SCR ablation residual is $h - D(E(h))$, where $h$ is both encoder input and reconstruction target \citep{karvonen2024targetedconcept}. Subtracting an MLP-output reconstruction from an MLP-input activation would mix activation spaces. The transcoder adapter therefore keeps the target residual $y - D(E(x))$ and adds it back after ablation. The patched target-hook value is
\[
\tilde y \;=\; D(z_{\setminus S}) \,+\, \bigl(y - D(z)\bigr),
\]
with $z = E(x)$ and $S$ the ablated latent set.

\subsection{First-letter absorption probes and main-feature selection}
\label{app:absorption_protocol}

The absorption protocol follows the first-letter setup of Chanin et al.~\citep{chanin2024absorption} and SAEBench \citep{karvonen2025saebench} with the source and target split required by transcoders. Implementation defaults from the SAEBench library are used for thresholds without per-paper tuning.

For each layer, both the source hook $x$ and the target hook $y$ are cached on first-letter prompts. The ground-truth first-letter probe is trained on target activations because the decoder rows used in the absorption comparison also live in target space. Twenty-six one-vs-rest linear probes are trained, and a letter is included in the absorption score only when its held-out target-space probe has $F_1 > 0.6$. A model-layer cell is scored only if at least $20$ letters pass this filter.

Main first-letter latents are selected from source-encoded activations. For each included letter, the SAEBench sparse-probing $k$-sweep runs up to $k=10$ on $z = E(x)$, and the selected latents are refit as a balanced binary logistic probe against the held-out first-letter labels. The main set $S_{\mathrm{main}}$ grows while the held-out $F_1$ improves by more than $0.03$, and the previous set is retained when the next $k$ does not pass that improvement rule. First-letter F1@1 and F1@5 in the results tables come from this same sparse-probing pass.

\subsection{Full and fractional absorption metrics}

For each included letter and qualifying token, let $p$ be the unit target-space probe direction, $d_j$ the unit decoder row for latent $j$, $a_j$ its source-encoded activation, and $P = y \cdot p$ the target activation's probe projection. Tokens are considered only when $P > 0$. The implementation multiplies decoder contributions by the model's output-scale factor before comparing them with $P$. This factor is $1.0$ for the controlled grid, so the correction is a no-op on the main results.

\textbf{Full absorption} is the binary parent-failure event used as the primary metric. A token counts as fully absorbed for a letter when all main latents are off, a non-main latent is sufficiently aligned to the target-space probe, and that single latent explains enough of the target probe projection,
\[
\max_{j \in S_{\mathrm{main}}} a_j < 10^{-8},
\quad
\max_{j \notin S_{\mathrm{main}}} d_j \!\cdot p \;\geq\; 0.025,
\quad
\max_{j \notin S_{\mathrm{main}}} \frac{a_j\, d_j \!\cdot p}{P} \;\geq\; 0.4.
\]
The maximum in the last two conditions is taken over non-main latents with positive target-probe contribution. The reported full-absorption score is the mean of this indicator over qualifying tokens and included letters.

\textbf{Fractional absorption} measures how much of the target-space probe projection is carried by absorbing non-main latents rather than the selected main latents. Candidate absorbing latents exclude $S_{\mathrm{main}}$, must satisfy $d_j \!\cdot p \geq 0.1$, and must have positive probe contribution. The implementation keeps the top three candidates by probe contribution and requires their total to explain at least $0.4 P$. For the remaining tokens,
\[
\mathrm{FracAbs}
\;=\;
\frac{\sum_{j \in S_{\mathrm{abs}}} a_j\, d_j \!\cdot p}
     {\sum_{j \in S_{\mathrm{abs}}} a_j\, d_j \!\cdot p
      \;+\; \sum_{j \in S_{\mathrm{main}}} a_j\, d_j \!\cdot p}.
\]
If the main contribution is non-positive and the absorbing candidates pass the projection threshold, the token receives score $1$. If the main contribution already accounts for the target projection, the token receives score $0$. Otherwise the absorbing contribution is capped by the target projection not already accounted for by main latents before applying the ratio above.

\subsection{AutoInterp configuration}
\label{app:autointerp_protocol}

We follow the SAEBench AutoInterp protocol \citep{karvonen2025saebench, paulo2024autointerp}. The judge model is \texttt{gpt-4.1-nano}. Architecture-by-layer cells score $1{,}000$ latents sampled with seed $68$ from those that fired more than $15$ times on the evaluation corpus. The corpus is \texttt{monology/pile-uncopyrighted} with 2M tokens at context length $128$. Generation shows the explainer model $10$ top-activating sequences and $5$ importance-weighted sequences. Scoring tests each generated explanation against a held-out set of $2$ top-activating, $10$ randomly sampled, and $2$ importance-weighted sequences. The reported number is the judge's classification accuracy averaged over the sampled latents.

\section{Per-layer results across the controlled grid}
\label{app:full_results}

This section reports the per-layer numbers underlying Table~\ref{tab:main_means} and Figure~\ref{fig:main_layer_metrics}.

\subsection{Reconstruction}

\begin{table}[H]
\centering
\small
\caption{Per-layer FVU. Lower is better.}
\label{tab:full_fvu}
\begin{tabular}{lccccc}
\toprule
Layer & Matryoshka & TopK & BatchTopK & ReLU & JumpReLU \\
\midrule
0  & 0.1010 & 0.1000 & \textbf{0.0884} & 0.0920 & 0.1082 \\
6  & 0.3885 & 0.3831 & \textbf{0.3677} & 0.4643 & 0.4221 \\
12 & 0.2912 & 0.2913 & \textbf{0.2768} & 0.3765 & 0.3220 \\
18 & 0.3347 & 0.3122 & \textbf{0.3096} & 0.3890 & 0.3717 \\
24 & 0.1511 & 0.1475 & \textbf{0.1438} & 0.2197 & 0.2096 \\
\midrule
Mean & 0.2533 & 0.2468 & \textbf{0.2373} & 0.3083 & 0.2867 \\
\bottomrule
\end{tabular}
\end{table}

\subsection{Full and fractional absorption}

\begin{table}[H]
\centering
\small
\caption{Per-layer full absorption. Lower is better. Underlies Figure~\ref{fig:main_layer_metrics}A.}
\label{tab:full_absorption}
\begin{tabular}{lccccc}
\toprule
Layer & Matryoshka & TopK & BatchTopK & ReLU & JumpReLU \\
\midrule
0  & 0.210 & 0.170 & 0.190 & \textbf{0.152} & 0.156 \\
6  & 0.142 & 0.178 & 0.124 & \textbf{0.043} & 0.056 \\
12 & 0.098 & 0.097 & 0.063 & \textbf{0.014} & 0.107 \\
18 & 0.117 & 0.114 & 0.094 & 0.180 & \textbf{0.051} \\
24 & 0.112 & 0.091 & 0.121 & \textbf{0.064} & 0.105 \\
\midrule
Mean & 0.136 & 0.130 & 0.118 & \textbf{0.091} & 0.095 \\
\bottomrule
\end{tabular}
\end{table}

\begin{table}[H]
\centering
\small
\caption{Per-layer fractional absorption. Lower is better.}
\label{tab:full_frac_abs}
\begin{tabular}{lccccc}
\toprule
Layer & Matryoshka & TopK & BatchTopK & ReLU & JumpReLU \\
\midrule
0  & 0.1919 & 0.1399 & 0.2265 & 0.1306 & \textbf{0.1304} \\
6  & 0.0343 & 0.0399 & 0.0431 & \textbf{0.0079} & 0.0185 \\
12 & 0.0281 & 0.0145 & 0.0139 & \textbf{0.0022} & 0.1196 \\
18 & 0.0710 & 0.0720 & 0.1095 & 0.1822 & \textbf{0.0678} \\
24 & 0.0147 & \textbf{0.0156} & 0.0196 & 0.0193 & 0.0370 \\
\midrule
Mean & 0.0680 & \textbf{0.0564} & 0.0825 & 0.0684 & 0.0746 \\
\bottomrule
\end{tabular}
\end{table}

\subsection{First-letter F1}

\begin{table}[H]
\centering
\small
\caption{Per-layer first-letter F1@1 from the absorption probing pass. Higher is better. Underlies Figure~\ref{fig:main_layer_metrics}B.}
\label{tab:full_abs_f1}
\begin{tabular}{lccccc}
\toprule
Layer & Matryoshka & TopK & BatchTopK & ReLU & JumpReLU \\
\midrule
0  & 0.3697 & \textbf{0.4544} & 0.3986 & 0.3958 & 0.4226 \\
6  & 0.5178 & 0.3788 & 0.5789 & 0.5076 & \textbf{0.6346} \\
12 & 0.3323 & 0.3317 & \textbf{0.3601} & 0.1482 & 0.3450 \\
18 & 0.6144 & 0.6901 & 0.7104 & 0.5397 & \textbf{0.7146} \\
24 & 0.3933 & 0.3534 & \textbf{0.4530} & 0.3393 & 0.3597 \\
\midrule
Mean & 0.4455 & 0.4417 & \textbf{0.5002} & 0.3861 & 0.4953 \\
\bottomrule
\end{tabular}
\end{table}

\begin{table}[H]
\centering
\small
\caption{Per-layer first-letter F1@5. Higher is better.}
\label{tab:full_letter_f5}
\begin{tabular}{lccccc}
\toprule
Layer & Matryoshka & TopK & BatchTopK & ReLU & JumpReLU \\
\midrule
0  & 0.3886 & \textbf{0.4920} & 0.4239 & 0.4126 & 0.4028 \\
6  & 0.4006 & 0.2793 & 0.4324 & 0.3785 & \textbf{0.6075} \\
12 & 0.2654 & 0.2506 & 0.2834 & 0.1699 & \textbf{0.3382} \\
18 & 0.6991 & 0.7239 & 0.7333 & 0.6835 & \textbf{0.7455} \\
24 & 0.4402 & 0.4387 & \textbf{0.5304} & 0.3627 & 0.4520 \\
\midrule
Mean & 0.4388 & 0.4369 & 0.4807 & 0.4014 & \textbf{0.5092} \\
\bottomrule
\end{tabular}
\end{table}

\subsection{Sparse probing}

\begin{table}[H]
\centering
\small
\caption{SAEBench sparse-probing top-1 test accuracy on mean-pooled source-encoded latents. Higher is better.}
\label{tab:full_sparse_top1}
\begin{tabular}{lccccc}
\toprule
Layer & Matryoshka & TopK & BatchTopK & ReLU & JumpReLU \\
\midrule
0  & 0.7347 & 0.7288 & 0.7127 & \textbf{0.7511} & 0.7325 \\
6  & 0.7540 & 0.7562 & 0.7878 & \textbf{0.8043} & 0.7784 \\
12 & 0.7212 & 0.6893 & 0.7122 & 0.7068 & \textbf{0.7250} \\
18 & 0.7924 & 0.7664 & 0.8030 & 0.7819 & \textbf{0.8382} \\
24 & 0.7876 & 0.7651 & 0.7809 & \textbf{0.8038} & 0.7800 \\
\midrule
Mean & 0.7580 & 0.7412 & 0.7593 & 0.7696 & \textbf{0.7708} \\
\bottomrule
\end{tabular}
\end{table}

\begin{table}[H]
\centering
\small
\caption{SAEBench sparse-probing top-5 test accuracy. Higher is better.}
\label{tab:full_sparse_top5}
\begin{tabular}{lccccc}
\toprule
Layer & Matryoshka & TopK & BatchTopK & ReLU & JumpReLU \\
\midrule
0  & 0.8020 & \textbf{0.8325} & 0.8021 & 0.8366 & 0.7996 \\
6  & 0.8804 & 0.8840 & 0.8852 & 0.8752 & \textbf{0.8877} \\
12 & \textbf{0.8157} & 0.7992 & 0.8055 & 0.7843 & 0.8007 \\
18 & 0.8939 & 0.8886 & 0.8911 & 0.8787 & \textbf{0.9023} \\
24 & \textbf{0.8869} & 0.8532 & 0.8679 & 0.8822 & 0.8573 \\
\midrule
Mean & \textbf{0.8558} & 0.8515 & 0.8504 & 0.8514 & 0.8495 \\
\bottomrule
\end{tabular}
\end{table}

\subsection{SCR}

\begin{table}[H]
\centering
\small
\caption{Per-layer SCR@10. Higher is better. Reported because every cell is positive, which confirms the feature intervention is moving the model in the intended direction.}
\label{tab:full_scr10}
\begin{tabular}{lccccc}
\toprule
Layer & Matryoshka & TopK & BatchTopK & ReLU & JumpReLU \\
\midrule
0  & 0.2585 & 0.0630 & \textbf{0.3094} & 0.2969 & 0.0950 \\
6  & 0.0905 & 0.1017 & \textbf{0.1060} & 0.0763 & 0.1000 \\
12 & 0.0682 & 0.0437 & 0.0584 & 0.0262 & \textbf{0.0815} \\
18 & \textbf{0.1718} & 0.1687 & 0.1572 & 0.1014 & 0.1540 \\
24 & 0.1991 & 0.1768 & \textbf{0.1994} & 0.1214 & 0.1609 \\
\midrule
Mean & 0.1576 & 0.1108 & \textbf{0.1661} & 0.1244 & 0.1183 \\
\bottomrule
\end{tabular}
\end{table}

\begin{table}[H]
\centering
\small
\caption{Per-layer SCR@20. Higher is better.}
\label{tab:full_scr20}
\begin{tabular}{lccccc}
\toprule
Layer & Matryoshka & TopK & BatchTopK & ReLU & JumpReLU \\
\midrule
0  & 0.1220 & 0.0732 & \textbf{0.3438} & 0.3423 & 0.1094 \\
6  & 0.1040 & 0.1228 & \textbf{0.1416} & 0.0843 & 0.1346 \\
12 & 0.0606 & 0.0372 & 0.0704 & 0.0396 & \textbf{0.0873} \\
18 & \textbf{0.2255} & 0.2082 & 0.2048 & 0.1189 & 0.2070 \\
24 & \textbf{0.2483} & 0.2362 & 0.2476 & 0.1385 & 0.1950 \\
\midrule
Mean & 0.1521 & 0.1355 & \textbf{0.2017} & 0.1447 & 0.1467 \\
\bottomrule
\end{tabular}
\end{table}

\subsection{AutoInterp}

\begin{table}[H]
\centering
\small
\caption{Per-layer AutoInterp score. Higher is better.}
\label{tab:full_autointerp}
\begin{tabular}{lccccc}
\toprule
Layer & Matryoshka & TopK & BatchTopK & ReLU & JumpReLU \\
\midrule
0  & \textbf{0.7821} & 0.7739 & 0.7741 & 0.7716 & 0.7516 \\
6  & 0.7595 & \textbf{0.7760} & 0.7716 & 0.7051 & 0.7638 \\
12 & 0.7368 & \textbf{0.7494} & 0.7437 & 0.6761 & 0.7214 \\
18 & 0.7728 & \textbf{0.7791} & 0.7785 & 0.7435 & 0.7738 \\
24 & 0.7662 & 0.7658 & \textbf{0.7764} & 0.7192 & 0.7686 \\
\midrule
Mean & 0.7635 & 0.7688 & \textbf{0.7689} & 0.7231 & 0.7558 \\
\bottomrule
\end{tabular}
\end{table}

\subsection{Eval-time \texorpdfstring{$L_0$}{L0} and dead features}
\label{app:l0_verification}

\begin{table}[H]
\centering
\scriptsize
\caption{Train and eval $L_0$ by layer (train\,/\,eval). TopK eval $L_0$ matches its train $L_0$ to within $0.4$ on every layer. Matryoshka and BatchTopK drift upward at evaluation by similar amounts. ReLU drifts the most. Mean $L_0$ drift across layers is: Matryoshka $+7.55$, TopK $+0.08$, BatchTopK $+7.84$, ReLU $+12.79$, JumpReLU $+5.53$.}
\label{tab:l0_verification}
\resizebox{\textwidth}{!}{
\begin{tabular}{lccccc}
\toprule
Layer & Matryoshka & TopK & BatchTopK & ReLU & JumpReLU \\
\midrule
0  & 115.00 / 124.91 & 113.66 / 114.04 & 115.00 / 124.76 & 110.51 / 128.83 & 102.15 / 107.79 \\
6  & 95.00  / 105.58 & 95.00  / 95.00  & 95.00  / 106.71 & 98.32  / 110.28 & 84.46  / 91.35 \\
12 & 111.00 / 122.03 & 111.00 / 111.00 & 111.00 / 123.93 & 119.28 / 139.14 & 107.47 / 123.26 \\
18 & 99.00  / 100.64 & 99.00  / 99.00  & 99.00  / 98.21  & 95.68  / 99.85  & 90.20  / 86.72 \\
24 & 96.00  / 100.57 & 96.00  / 96.00  & 96.00  / 101.58 & 96.25  / 105.91 & 86.41  / 89.25 \\
\bottomrule
\end{tabular}
}
\end{table}

\begin{table}[H]
\centering
\small
\caption{Dead-latent counts at the end of training. A latent is dead if it has not fired in the last 1000 training batches above the dead-feature threshold $10^{-8}$. ReLU has between $34\%$ and $74\%$ dead latents on the middle and late layers. JumpReLU is intermediate. The hard-sparse models stay below $0.8\%$ on every layer.}
\label{tab:dead_features}
\begin{tabular}{lccccc}
\toprule
Layer & Matryoshka & TopK & BatchTopK & ReLU & JumpReLU \\
\midrule
0  & 1   & 0   & 0  & 0       & 0 \\
6  & 21  & 10  & 12 & 8{,}200 & 2{,}107 \\
12 & 52  & 128 & 55 & 12{,}106 & 4{,}324 \\
18 & 1   & 0   & 0  & 5{,}505  & 727 \\
24 & 3   & 0   & 3  & 8{,}814  & 711 \\
\bottomrule
\end{tabular}
\end{table}

\subsection{Aggregate comparison and metric correlations}
\label{app:aggregate}

\begin{table}[H]
\centering
\small
\caption{Matryoshka vs.\ BatchTopK across the five reported layers. Mean $\Delta$ subtracts the BatchTopK value from the Matryoshka value. Negative deltas favor Matryoshka on lower-is-better metrics.}
\label{tab:mat_vs_bt_delta}
\begin{tabular}{lccc}
\toprule
Metric & Direction & Mean $\Delta$ & Matryoshka wins \\
\midrule
FVU & lower & $+0.0160$ & 0/5 \\
Full absorption & lower & $+0.0174$ & 1/5 \\
Fractional absorption & lower & $-0.0145$ & 4/5 \\
AutoInterp & higher & $-0.0054$ & 1/5 \\
Sparse probing top-1 & higher & $-0.0013$ & 3/5 \\
Sparse probing top-5 & higher & $+0.0054$ & 3/5 \\
First-letter F1@1 & higher & $-0.0547$ & 0/5 \\
First-letter F1@5 & higher & $-0.0419$ & 0/5 \\
SCR@20 & higher & $-0.0496$ & 2/5 \\
\bottomrule
\end{tabular}
\end{table}

\begin{table}[H]
\centering
\small
\caption{Pearson correlations across the 25 architecture-by-layer cells.}
\label{tab:metric_corr}
\begin{tabular}{lcp{0.45\textwidth}}
\toprule
Metric pair & $r$ & Reading \\
\midrule
FVU vs.\ full absorption                  & $-0.490$ & Worse reconstruction coincides with lower measured absorption. \\
Full absorption vs.\ first-letter F1@1     & $+0.011$ & Essentially uncorrelated. The two diagnostics in the main text are independent evidence. \\
First-letter F1@1 vs.\ AutoInterp          & $+0.520$ & First-letter quality partly tracks automated explanations. \\
Sparse probing top-1 vs.\ AutoInterp       & $+0.233$ & Broad sparse probing is a weaker proxy for explanation quality in this comparison. \\
FVU vs.\ AutoInterp                        & $-0.378$ & Better reconstruction weakly tracks better explanations. \\
\bottomrule
\end{tabular}
\end{table}

\subsection{Layer-12 per-letter absorption}

\begin{table}[H]
\centering
\scriptsize
\caption{Layer-12 per-letter absorption gaps for Matryoshka vs.\ BatchTopK. Gaps subtract the BatchTopK value from the Matryoshka value, so negative values favor Matryoshka. Matryoshka has lower full absorption on $7$ of $26$ letters and lower fractional absorption on $7$ of $26$. The mean full-absorption gap remains positive ($+0.019$) even after removing the large G outlier.}
\label{tab:l12_per_letter_abs_gaps}
\begin{tabular}{lcc lcc}
\toprule
Letter & $\Delta$ full & $\Delta$ frac. & Letter & $\Delta$ full & $\Delta$ frac. \\
\midrule
A & $-0.068$ & $+0.102$ & N & $+0.059$ & $+0.027$ \\
B & $+0.013$ & $+0.035$ & O & $+0.067$ & $+0.038$ \\
C & $+0.047$ & $+0.007$ & P & $+0.063$ & $+0.105$ \\
D & $+0.063$ & $+0.002$ & Q & $+0.031$ & $+0.013$ \\
E & $+0.017$ & $+0.000$ & R & $+0.030$ & $+0.003$ \\
F & $+0.023$ & $+0.043$ & S & $+0.080$ & $-0.016$ \\
G & $+0.453$ & $+0.007$ & T & $+0.036$ & $+0.008$ \\
H & $+0.079$ & $-0.002$ & U & $+0.060$ & $-0.003$ \\
I & $-0.008$ & $+0.025$ & V & $+0.038$ & $+0.022$ \\
J & $-0.037$ & $-0.005$ & W & $+0.057$ & $-0.007$ \\
K & $-0.124$ & $-0.001$ & X & $-0.081$ & $-0.079$ \\
L & $-0.003$ & $+0.019$ & Y & $+0.030$ & $+0.021$ \\
M & $+0.013$ & $+0.004$ & Z & $-0.012$ & $+0.000$ \\
\bottomrule
\end{tabular}
\end{table}

\section{Extended mechanism analysis}
\label{app:mechanism_tables}

This section gives the full supporting analysis for \S\ref{sec:mechanism}. App.~\ref{app:single_latent_extended} extends the single-latent derivation. App.~\ref{app:bridge_extended} reports the layer-12 bridge controls underlying Table~\ref{tab:sae_bridge_controls}. App.~\ref{app:source_target_geometry} through App.~\ref{app:group_covariance_extended} cover the group-level diagnostics. App.~\ref{app:gap_decomposition} and App.~\ref{app:interventions} give the gap decomposition and intervention recipes underlying Table~\ref{tab:interventions_l12}. App.~\ref{app:joint_xy} gives the recipe and the remaining results for the joint loss in \S\ref{sec:mechanism:joint}.

\subsection{Extended derivation of single-latent target covariance}
\label{app:single_latent_extended}

\paragraph{Single latent.}
Fix a centered residual $r = t - \bar t$ with $t = x$ for an SAE and $t = y$ for a transcoder, and a non-negative latent activation $a_i(x)$. The least-squares fit
\[
\min_{d_i}\;\mathbb{E}\bigl[\|r - a_i(x)\,d_i\|_2^2\bigr]
\]
has solution $d_i^{\star} = \mathbb{E}[a_i r] / \mathbb{E}[a_i^2]$ and MSE reduction
\begin{equation}
\Delta_i \;=\; \frac{\|\mathbb{E}[a_i r]\|_2^2}{\mathbb{E}[a_i^2]}.
\label{eq:target_covariance_app}
\end{equation}
Equation~\ref{eq:target_covariance_app} shows that a reconstruction objective rewards a latent direction that covaries with the target residual.

\paragraph{Multiple latents.}
With $K$ latents and activation matrix $A \in \mathbb{R}^{N \times K}$ stacked over a sample of $N$ token activations, and centered targets $R \in \mathbb{R}^{N \times d}$, the joint least-squares fit for the decoder block $D \in \mathbb{R}^{K \times d}$ at fixed $A$ gives
\[
D^{\star} \;=\; (A^\top A)^{-1} A^\top R,
\qquad
\Delta_{1:K} \;=\; \tfrac{1}{N}\,\mathrm{tr}\bigl(R^\top P_A R\bigr),
\]
where $P_A = A(A^\top A)^{-1} A^\top$ is the projector onto the column span of the latent activations. When the latent activations are orthogonal in the population sense ($\mathbb{E}[a_i a_j] = 0$ for $i \ne j$), $\Delta_{1:K} = \sum_{i=1}^{K} \Delta_i$. When the activations are correlated, $\Delta_{1:K}$ generally differs from this sum. It falls below the sum when latents carry redundant components, which the sum of single-latent reductions counts more than once, and it can exceed the sum in suppression cases, where a combination of correlated latents fits the target better than the latents do separately.

\paragraph{Implication for prefix order.}
For a Matryoshka with cumulative prefixes $p_1 < \cdots < p_G = m$, a latent assigned to group $g$ (i.e., $p_{g-1} < i \le p_g$, with $p_0 = 0$) appears in prefix losses $g, g+1, \ldots, G$. Its decoder direction therefore receives gradient from $G - g + 1$ reconstruction terms. Holding $a_i$ fixed, the per-step gradient pressure on $d_i$ scales with this multiplicity. Latents whose target covariance $\|\mathbb{E}[a_i r]\|_2^2 / \mathbb{E}[a_i^2]$ is high are correspondingly more useful early.

\paragraph{Limits of the calculation.}
Equation~\ref{eq:target_covariance_app} treats $a_i$ as fixed. The full Matryoshka objective optimizes the encoder and the decoder jointly, with the activation function and the AuxK term shaping which latents can be active for any given token. The single-latent calculation tells us which directions a prefix loss favors per unit of activation budget. It does not derive the trained ordering, and it does not predict which latents the encoder will instantiate. The empirical group-level breakdown of App.~\ref{app:group_covariance_extended} provides the corresponding measurement.

\subsection{SAE bridge controls}
\label{app:bridge_extended}

The bridge controls in Table~\ref{tab:sae_bridge_controls} use the layer-12 source and target hooks, the same data source, width, seed, optimizer, native-scale convention, decoder unit-norm constraint, AuxK setting, and absorption evaluator as the layer-12 transcoder run of the controlled grid. The two SAE controls differ only in the identity map being reconstructed, source-space $x \to x$ at \texttt{ln2.hook\_normalized} or target-space $y \to y$ at \texttt{hook\_mlp\_out}. In the SAE controls the encoder and decoder live in the same hook space, so the absorption evaluator does not apply the target-space probe conversion required for the transcoder. The map is what changes between the three rows. The layer-12 numbers from the main text are repeated below for cross-reference.

\begin{table}[H]
\centering
\small
\caption{Layer-12 SAE bridge controls. Lower is better for FVU and absorption. Higher is better for first-letter F1@1.}
\label{tab:sae_bridge_controls_app}
\begin{tabular}{llcccc}
\toprule
Map & Architecture & FVU $\downarrow$ & Full abs. $\downarrow$ & Frac.\ abs. $\downarrow$ & F1@1 $\uparrow$ \\
\midrule
$x \to x$ SAE & BatchTopK  & 0.2122 & 0.0272 & 0.0683 & \textbf{0.7052} \\
              & Matryoshka & 0.2277 & \textbf{0.0164} & \textbf{0.0451} & 0.6273 \\
\midrule
$y \to y$ SAE & BatchTopK  & 0.2611 & 0.1099 & 0.0560 & 0.1193 \\
              & Matryoshka & 0.2727 & \textbf{0.1032} & \textbf{0.0499} & \textbf{0.1284} \\
\midrule
$x \to y$ TC  & BatchTopK  & 0.2768 & \textbf{0.0628} & \textbf{0.0139} & \textbf{0.3601} \\
              & Matryoshka & 0.2912 & 0.0983 & 0.0281 & 0.3323 \\
\bottomrule
\end{tabular}
\end{table}

The bridge is run only at layer 12 because the controlled grid for the main paper is the budget-binding compute. Layer 12 sits in the middle of the five reported layers and is the layer at which the absorption diagnostic is sharpest under matched $L_0$ (Table~\ref{tab:full_absorption}).

\subsection{Prefix FVU}

\begin{table}[H]
\centering
\small
\caption{Checkpoint prefix FVU on the main Matryoshka runs at 500M tokens. Lower is better. Late-prefix gains are smallest at layer 24.}
\label{tab:prefix_fvu}
\begin{tabular}{lccccc}
\toprule
Layer & G0 & G0--1 & G0--2 & G0--3 & G0--4 (full) \\
\midrule
0    & 0.240 & 0.194 & 0.157 & 0.126 & 0.101 \\
6    & 0.600 & 0.535 & 0.485 & 0.436 & 0.388 \\
12   & 0.425 & 0.376 & 0.342 & 0.313 & 0.289 \\
18   & 0.563 & 0.483 & 0.420 & 0.373 & 0.333 \\
24   & 0.227 & 0.199 & 0.180 & 0.164 & 0.153 \\
\midrule
Mean & 0.411 & 0.357 & 0.317 & 0.283 & 0.253 \\
\bottomrule
\end{tabular}
\end{table}

\subsection{Source and target letter geometry}
\label{app:source_target_geometry}

The \emph{hierarchy-misalignment} account predicts that source and target activations carry different first-letter geometry on the layers where the gap is largest. Linear-probe $F_1$ is measured on held-out tokens for each of the 26 first-letter probes. The mean-shift ratio $\rho_\ell$ for letter $\ell$ is
\[
\rho_\ell \;=\; \frac{\|\mu^{y}_{\ell+} - \mu^{y}_{\ell-}\|_2}{\|\mu^{x}_{\ell+} - \mu^{x}_{\ell-}\|_2},
\]
where $\mu^{\cdot}_{\ell\pm}$ are the class-conditional means at the source or target hook. A value $\rho_\ell < 1$ means the target mean shift is smaller than the source mean shift.

\begin{table}[H]
\centering
\small
\caption{First-letter probe geometry on the reported layers. Linear-probe $F_1$ on source ($x$) vs.\ target ($y$). $\rho_\ell$ is the target-to-source mean-shift ratio averaged across letters.}
\label{tab:source_target_probe}
\begin{tabular}{cccccc}
\toprule
Layer & Source $F_1$ & Target $F_1$ & $\Delta F_1$ & Mean $\rho_\ell$ & $\rho_\ell < 1$ letters \\
\midrule
0  & 0.922 & 0.767 & $-0.155$ & 1.39 & 1 / 26 \\
6  & 0.900 & 0.805 & $-0.095$ & 0.71 & 26 / 26 \\
12 & 0.866 & 0.771 & $-0.095$ & 0.64 & 26 / 26 \\
18 & 0.898 & 0.912 & $+0.014$ & 0.80 & 19 / 26 \\
24 & 0.859 & 0.810 & $-0.049$ & 0.79 & 23 / 26 \\
\bottomrule
\end{tabular}
\end{table}

Layers 6 and 12 are unambiguous, with higher source $F_1$ and $\rho_\ell < 1$ on every letter. Layer 18 is the partial counterexample (target $F_1$ slightly higher), but most of its $\rho_\ell$ are still below one.

\subsection{Per-group target covariance and letter detectors}
\label{app:group_covariance_extended}

For each Matryoshka latent $i$ in a trained run, the per-latent target-covariance score is the empirical version of Equation~\ref{eq:target_covariance_app},
\[
\widehat{\Delta}_i \;=\; \frac{\|\widehat{\mathbb{E}}[a_i r]\|_2^2}{\widehat{\mathbb{E}}[a_i^2]},
\qquad r = y - \bar y.
\]
Group-level shares are obtained by summing $\widehat{\Delta}_i$ over the latents in each group and dividing by the total over the dictionary. The source-side score replaces $r = y - \bar y$ with $r = x - \bar x$.

For each letter $\ell$, the \emph{best one-feature letter detector} in a Matryoshka transcoder is selected by the SAEBench $k=1$ sparse-probing pipeline on the held-out first-letter probe data. A multi-class linear probe with an $L_1$ penalty is trained on latent activations, and the single latent with the largest positive coefficient for letter $\ell$ is refit as a balanced binary logistic regression. Counts in Table~\ref{tab:target_covariance} aggregate this assignment over the 26 letters and the 5 main-grid layers, giving 130 letter-by-layer pairs.

\begin{table}[H]
\centering
\small
\caption{Per-group target and source covariance shares vs.\ dictionary share, summed across the five main-grid Matryoshka layers. Ratios above $1.0$ mark over-representation. The best-letter count is over 130 letter-layer pairs.}
\label{tab:target_covariance}
\begin{tabular}{cccccc}
\toprule
Group & Dict share & Target / dict & Source / dict & Best letters & Best-letter / dict \\
\midrule
G0 & 6.25\% & 3.25 & 2.68 & 14 & 1.72 \\
G1 & 6.25\% & 1.79 & 1.64 & 19 & 2.34 \\
G2 & 12.5\% & 1.21 & 1.20 & 24 & 1.48 \\
G3 & 25.0\% & 0.86 & 0.91 & 28 & 0.86 \\
G4 & 50.0\% & 0.64 & 0.71 & 45 & 0.69 \\
\bottomrule
\end{tabular}
\end{table}

Target covariance is monotone across groups, with G0 carrying $3.25\times$ its dictionary share and G4 carrying $0.64\times$ its share (Table~\ref{tab:target_covariance}). Source covariance has the same direction but is less concentrated in G0 ($2.68\times$ vs.\ $3.25\times$), consistent with the mean-shift ratios of Table~\ref{tab:source_target_probe}. Best-letter detectors do not track target covariance closely. They peak in G1 at $2.34\times$ rather than G0, and are spread more evenly across groups than target covariance is. The cleanest layer-level instance is layer 12, where G0 contains zero of the 26 best one-feature letter detectors while G4 contains most of them, even though G0 carries non-trivial target covariance.

\subsection{Decomposition of the layer-12 absorption gap}
\label{app:gap_decomposition}

The layer-12 Matryoshka vs.\ BatchTopK full-absorption gap is
\[
\mathrm{gap} \;=\; \mathrm{FullAbs}_{\mathrm{Mat}} - \mathrm{FullAbs}_{\mathrm{BT}} \;=\; 0.0983 - 0.0628 \;=\; 0.0355.
\]
Each intervention in App.~\ref{app:interventions} closes a fraction of this gap. We define the closure for an intervention $\mathcal{I}$ as
\[
\mathrm{close}(\mathcal{I}) \;=\; \frac{\mathrm{FullAbs}_{\mathrm{Mat}} - \mathrm{FullAbs}_{\mathrm{Mat}+\mathcal{I}}}{\mathrm{gap}}.
\]

\begin{table}[H]
\centering
\small
\caption{Share of the layer-12 full-absorption gap closed by each intervention, derived from Table~\ref{tab:interventions_l12}. Closures above $100\%$ overshoot the BatchTopK level.}
\label{tab:gap_decomposition}
\begin{tabular}{lccc}
\toprule
Intervention & Full abs.\ after & $\Delta$ from baseline & Share of gap closed \\
\midrule
Groupwise BatchTopK routing & 0.0846 & $-0.0137$ & 38.6\% \\
Frozen $D_y$ predictor      & 0.0606 & $-0.0377$ & 106.2\% \\
Skip residual ($r = y - (xA + c)$) & 0.0965 & $-0.0018$ & 5.1\% \\
\bottomrule
\end{tabular}
\end{table}

The interventions are not strictly additive because they touch different parts of the training stack. Capacity reallocation between groups (groupwise routing) closes about $39\%$ of the gap, so a meaningful fraction is consistent with capacity allocation but the majority is unaccounted for. Replacing the trained decoder with a frozen $y$-space SAE decoder closes more than the entire gap, while collapsing first-letter F1@1 to the $y \to y$ Matryoshka SAE level. Removing the linearly $x$-predictable component of $y$ closes only $5\%$ of the absorption gap but again collapses F1@1, which says that the linear component carries first-letter signal even though it does not carry the absorption signal.

\subsection{Intervention recipes}
\label{app:interventions}

This section gives the results and implementation details for the three layer-12 interventions in Table~\ref{tab:interventions_l12}. All variants use the layer-12 \defaulttwo{} recipe (seed 49, 500M token budget, native scale) unless stated otherwise.

\begin{table}[H]
\centering
\small
\caption{Layer-12 interventions on the Matryoshka transcoder. Reference rows are the matched-recipe baselines from Table~\ref{tab:sae_bridge_controls}. $D_y$ frozen $=$ predictor trained against a frozen $y \to y$ Matryoshka SAE decoder. Skip residual $=$ frozen ridge skip $xA+c$ with the sparse Matryoshka dictionary trained on $y - (xA+c)$.}
\label{tab:interventions_l12}
\begin{tabular}{lccc}
\toprule
Variant & Full abs.\ $\downarrow$ & Frac.\ abs.\ $\downarrow$ & F1@1 $\uparrow$ \\
\midrule
Matryoshka TC (baseline)        & 0.0983 & 0.0281 & 0.3323 \\
\quad + groupwise routing       & 0.0846 & 0.0237 & 0.3060 \\
\quad + frozen $D_y$            & 0.0606 & 0.0108 & 0.1536 \\
\quad + skip residual           & 0.0965 & 0.0105 & 0.1654 \\
\midrule
BatchTopK TC (baseline)         & 0.0628 & 0.0139 & 0.3601 \\
$y \to y$ Matryoshka SAE        & 0.1032 & 0.0499 & 0.1284 \\
\bottomrule
\end{tabular}
\end{table}

\paragraph{Groupwise BatchTopK routing.}
The baseline Matryoshka activation function applies a single BatchTopK selection across all five groups. The groupwise variant runs an independent BatchTopK selection inside each group, with per-group $k$ allocated proportionally to the group's dictionary share so that the total active count matches the layer-12 target $L_0 = 111$. Per-group $k$ values use largest-remainder rounding. Each group first receives $\lfloor s_g \cdot 111 \rfloor$ for its dictionary share $s_g$, which gives $(6, 6, 13, 27, 55)$ and sums to $107$, and the remaining four units go to the groups with the largest fractional parts, giving $(7, 7, 14, 28, 55)$. Each group runs its own threshold-EMA for evaluation. All other settings are identical to the baseline.

\paragraph{Frozen $D_y$ predictor.}
A separately trained $y \to y$ Matryoshka SAE supplies the decoder $D_y$, decoder bias $b_y$, and the BatchTopK threshold for evaluation. The $y$-space SAE is the layer-12 row of Table~\ref{tab:sae_bridge_controls_app}, trained under the same recipe as the controlled grid with $t = y$. During the bridge run, $D_y$ and $b_y$ are frozen, and only the predictor $h(x)$ is trained on the cross-space loss
\[
\mathcal{L}(h) \;=\; \sum_{i=1}^{G} \mathbb{E}\bigl\|y - D_{y,1:p_i}\,\sigma\bigl(h(x)\bigr)_{1:p_i} - b_y\bigr\|_2^2,
\]
where $\sigma$ is the BatchTopK-with-frozen-threshold activation function inherited from $D_y$. The predictor architecture is identical to the encoder in the baseline transcoder, namely a single linear map $W_h \in \mathbb{R}^{d \times m}$ with bias and no nonlinearity before $\sigma$.
For the reported row, the saved run config has \texttt{predictor\_arch=matryoshka}; the instantiated predictor is one affine layer from $d=2304$ source dimensions to $m=16{,}384$ latent preactivations, with no hidden layer.

\paragraph{Skip residual.}
Paulo et al.\ define a skip transcoder in column-vector notation as $f(x)=W_2\mathrm{TopK}(W_1x+b_1)+W_{\mathrm{skip}}x+b_2$ \citep{paulo2025transcodersbeat}. In our row-vector notation, the corresponding linear skip term is $xA$; we fold the output-bias role into the fitted skip and write the frozen affine map as $\hat y_{\mathrm{skip}}=xA+c$. We fit this map by ridge regression on layer-12 activation pairs from the same Pile stream, and use it to residualize the sparse-dictionary target rather than treating the result as a tuned skip-transcoder baseline. The ridge moment fit uses $50{,}000{,}000$ token activations for training and the next $5{,}000{,}000$ token activations as the held-out split for alpha selection, all from \texttt{monology/pile-uncopyrighted} \texttt{train}. The selected ridge coefficient is $\alpha = 10^{-4}$ in the code's scale, corresponding to $\lambda = 5.2648783{\times}10^{-5}$ after multiplication by $\mathrm{tr}(C_{xx})/d$. The held-out skip-only FVU is $0.3791$, so the held-out coefficient of determination is $R^2 = 1-\mathrm{FVU}=0.6209$. The sparse Matryoshka dictionary is then trained on the residual target $r = y - \hat y_{\mathrm{skip}}$ under the \defaulttwo{} recipe. Reported FVU and absorption metrics evaluate the full target $y$, namely $\hat y = \hat y_{\mathrm{skip}} + D\,\sigma(E(x)) + b_{\mathrm{dec}}$, against the original $y$.

\subsection{Joint source and target prefix loss}
\label{app:joint_xy}

The source decoder $D_x \in \mathbb{R}^{m \times d}$ and bias $b_x$ read the same BatchTopK code as the target decoder. Prefix $i$ reconstructs $\hat{x}^{(i)} = a_{1:p_i} D_{x,1:p_i} + b_x$ with the same group boundaries and group weights as the $y$ path, and flat BatchTopK uses its single full prefix. The scale $\lambda$ in Eq.~\eqref{eq:joint_loss} is the ratio of the per-batch variances of $y$ and $x$, computed without gradient on every batch, so $w=1$ weights the two terms equally and the $y$ loss keeps its baseline scale. Rows of $D_x$ are kept at unit norm with the same radial gradient projection as the target decoder. Training otherwise uses the \defaulttwo{} recipe of the matching baseline (seed, per-layer $k$, AuxK, and the 500M token budget). The joint runs stream the data without shuffling, as at seed 49, whereas the seed-50 baselines in Table~\ref{tab:joint_xy} come from the multi-seed check with a shuffled stream (Appendix~\ref{app:seed_check}), so the seed-50 rows change the data order as well as the loss. The evaluation adapter loads only the encoder, $D_y$, $b_y$, and the thresholds, so every reported metric reads the $y$ path. Table~\ref{tab:joint_xy_app} gives the sparsity and reconstruction side of Table~\ref{tab:joint_xy}. Eval $L_0$ stays within 3.1 of each baseline, dead latents change by at most 37 of 16{,}384, and $w=0.5$ keeps most of the absorption drop for a $5.8\%$ $y$-FVU cost against $13.0\%$ at $w=1$. Layer 18 has no $x \to x$ SAE reference, so we cannot say what level the source term should reach there.

\begin{table}[H]
\centering
\small
\caption{Joint loss runs, sparsity and reconstruction cost. $y$-FVU change is relative to the plain transcoder. Eval $L_0$ and dead latents are given as plain / joint. Seed 49 and $w=1$ unless noted.}
\label{tab:joint_xy_app}
\begin{tabular}{llccc}
\toprule
Architecture & Run & $y$-FVU change & Eval $L_0$ & Dead latents \\
\midrule
Matryoshka & L6           & $+9.8\%$  & 105.6 / 102.9 & 21 / 19 \\
           & L12          & $+13.0\%$ & 122.0 / 122.8 & 52 / 75 \\
           & L12, seed 50 & $+12.7\%$ & 121.6 / 122.5 & 71 / 108 \\
           & L12, $w=0.5$ & $+5.8\%$  & 122.0 / 123.5 & 52 / 50 \\
           & L18          & $+13.7\%$ & 100.6 / 103.1 & 1 / 5 \\
\midrule
BatchTopK  & L6           & $+9.3\%$  & 106.7 / 105.5 & 12 / 15 \\
           & L12          & $+15.3\%$ & 123.9 / 124.3 & 55 / 89 \\
           & L12, seed 50 & $+14.5\%$ & 121.5 / 124.6 & 46 / 59 \\
\bottomrule
\end{tabular}
\end{table}

Fractional absorption under the joint loss is driven by a few letters. At layer 12 with $w=0.5$, the letters g, j, and o ($0.79$, $0.79$, and $0.64$) account for 87\% of the mean, and at seed 50 the letter v ($0.53$) accounts for 74\%. At layer 18 the increase is broader, with y, u, and w holding 55\% of the total. Probe positives are not small (a median of about 1{,}180 true positives per letter and at least 91 for every letter), so these increases are unlikely to be sampling noise. We report full absorption and F1@1 as the outcome of the test and make no claim about fractional absorption under the joint loss.

Two controls remain open. An auxiliary head with a target other than $x$ would separate source reconstruction from generic regularization of the code, and $x \to x$ SAE pairs at layers 6 and 18 would give the SAE reference that layer 12 has in Table~\ref{tab:sae_bridge_controls}.

\section{Robustness and scope checks}
\label{app:robustness}

\subsection{Multi-seed reproduction}
\label{app:seed_check}

Seeds 50 and 51 rerun the 16k Matryoshka vs.\ BatchTopK comparison at layers 6, 12, and 18 with the per-layer $k$, token budget, dataset source, scaling convention, AuxK setting, and absorption pipeline of seed 49. Seed 49 streams the data without shuffling. All other seed runs shuffle the stream with a buffer of 1{,}000 sequences seeded by the run seed, except layer 12 at seed 51, which used 10{,}000 sequences in an earlier version of our pipeline. The data-order control keeps the seed-51 initialization and shuffles the stream with seed 50, which reproduces the data order of the layer-12 seed-50 runs. Within every pair both architectures see the same data stream, so each paired gap is internally valid. We report absorption and first-letter probing, the evaluations completed for every pair.

\begin{table}[H]
\centering
\small
\caption{16k multi-seed Matryoshka vs.\ BatchTopK. Each cell gives Matryoshka / BatchTopK. The gap is Matryoshka minus BatchTopK on full absorption, so a positive gap favours BatchTopK. Lower is better for absorption, and higher is better for first-letter F1@1. The last row keeps the seed-51 initialization and uses the seed-50 data order.}
\label{tab:l12_multiseed}
\setlength{\tabcolsep}{4pt}
\begin{tabular}{llcccc}
\toprule
Layer & Seed & Full abs. $\downarrow$ & Frac. abs. $\downarrow$ & First-letter F1@1 $\uparrow$ & Full gap \\
\midrule
\multirow{3}{*}{6}  & 49 & 0.1420 / 0.1245 & 0.0343 / 0.0431 & 0.5178 / 0.5789 & $+0.0175$ \\
                    & 50 & 0.1171 / 0.1114 & 0.0462 / 0.0482 & 0.4978 / 0.5618 & $+0.0057$ \\
                    & 51 & 0.1361 / 0.1369 & 0.0247 / 0.0386 & 0.4657 / 0.5063 & $-0.0008$ \\
\midrule
\multirow{3}{*}{12} & 49 & 0.0983 / 0.0628 & 0.0281 / 0.0139 & 0.3323 / 0.3601 & $+0.0355$ \\
                    & 50 & 0.1092 / 0.1046 & 0.0269 / 0.0210 & 0.2892 / 0.3111 & $+0.0046$ \\
                    & 51 & 0.1043 / 0.0809 & 0.0264 / 0.0143 & 0.2958 / 0.3306 & $+0.0234$ \\
\midrule
\multirow{3}{*}{18} & 49 & 0.1170 / 0.0938 & 0.0710 / 0.1095 & 0.6144 / 0.7104 & $+0.0232$ \\
                    & 50 & 0.0928 / 0.0830 & 0.0566 / 0.0539 & 0.6691 / 0.6468 & $+0.0098$ \\
                    & 51 & 0.0969 / 0.1016 & 0.0384 / 0.0956 & 0.6788 / 0.6642 & $-0.0047$ \\
\midrule
\multicolumn{2}{l}{Mean gap over 9 pairs (std.)} & $+0.0127$ ($0.0131$) & $-0.0095$ ($0.0240$) & $-0.0344$ ($0.0375$) & \\
\midrule
12 & 51 / data 50 & 0.0947 / 0.0948 & 0.0264 / 0.0123 & 0.2651 / 0.3953 & $-0.0001$ \\
\bottomrule
\end{tabular}
\end{table}

BatchTopK has lower full absorption in 7 of the 9 pairs, and the other two (layers 6 and 18 at seed 51) lie within $0.005$. First-letter F1@1 favours BatchTopK in 7 of 9 pairs, with both exceptions at layer 18. Fractional absorption favours Matryoshka at layer 6 in all three seeds and BatchTopK at layer 12 in all three, so the full vs.\ fractional asymmetry of \S\ref{sec:results:mat_vs_batchtopk} holds by layer rather than uniformly. The largest Matryoshka advantage in any pair is $0.0047$ at layer 18, about 5\% of BatchTopK's value, against the 40\% reduction that the $x \to x$ Matryoshka SAE gives at layer 12 ($0.0164$ vs.\ $0.0272$). Keeping the seed-51 initialization and switching to the seed-50 data order moves the layer-12 gap from $+0.0234$ to $-0.0001$, so data order contributes on the same scale as initialization. Three runs per layer are a calibration on run-to-run variation and are too small for a $p$-value.

\subsection{Dictionary-width sweep}
\label{app:width_sweep}

The width sweep checks how the layer-6, 12, and 18 ordering moves as $m$ changes. The 16k rows are the controlled-grid values. The 8k and 32k checkpoints reuse the same seed (49), 500M Pile token budget, optimizer, $1\!\times$ scaling, AuxK setting, and dyadic cumulative prefix fractions $(1/16, 1/8, 1/4, 1/2, 1)$. Only $m$ and the absolute Matryoshka group sizes scale.

\begin{table}[H]
\centering
\scriptsize
\caption{Absorption width sweep, single seed. Lower is better. ``Matryoshka wins'' counts the 26 letters on which Matryoshka has lower absorption than BatchTopK (full / fractional).}
\label{tab:width_sweep}
\begin{tabular}{llcccc}
\toprule
Layer & Width & Architecture & Full abs. $\downarrow$ & Frac. abs. $\downarrow$ & Matryoshka wins (full / frac) \\
\midrule
\multirow{6}{*}{6}
& \multirow{2}{*}{8{,}192}  & Matryoshka & 0.1181 & 0.0237 & \multirow{2}{*}{5 / 7} \\
&                           & BatchTopK  & 0.0860 & 0.0087 & \\
\cmidrule(lr){2-6}
& \multirow{2}{*}{16{,}384} & Matryoshka & 0.1420 & 0.0343 & \multirow{2}{*}{9 / 13} \\
&                           & BatchTopK  & 0.1245 & 0.0431 & \\
\cmidrule(lr){2-6}
& \multirow{2}{*}{32{,}768} & Matryoshka & 0.1633 & 0.0992 & \multirow{2}{*}{13 / 19} \\
&                           & BatchTopK  & 0.1635 & 0.0870 & \\
\midrule
\multirow{6}{*}{12}
& \multirow{2}{*}{8{,}192}  & Matryoshka & 0.1246 & 0.0122 & \multirow{2}{*}{14 / 2} \\
&                           & BatchTopK  & 0.0935 & 0.0040 & \\
\cmidrule(lr){2-6}
& \multirow{2}{*}{16{,}384} & Matryoshka & 0.0983 & 0.0281 & \multirow{2}{*}{7 / 7} \\
&                           & BatchTopK  & 0.0628 & 0.0139 & \\
\cmidrule(lr){2-6}
& \multirow{2}{*}{32{,}768} & Matryoshka & 0.1342 & 0.0678 & \multirow{2}{*}{14 / 13} \\
&                           & BatchTopK  & 0.1739 & 0.0957 & \\
\midrule
\multirow{6}{*}{18}
& \multirow{2}{*}{8{,}192}  & Matryoshka & 0.1277 & 0.1003 & \multirow{2}{*}{5 / 7} \\
&                           & BatchTopK  & 0.0476 & 0.0384 & \\
\cmidrule(lr){2-6}
& \multirow{2}{*}{16{,}384} & Matryoshka & 0.1170 & 0.0710 & \multirow{2}{*}{7 / 16} \\
&                           & BatchTopK  & 0.0938 & 0.1095 & \\
\cmidrule(lr){2-6}
& \multirow{2}{*}{32{,}768} & Matryoshka & 0.1376 & 0.0762 & \multirow{2}{*}{10 / 14} \\
&                           & BatchTopK  & 0.1181 & 0.0929 & \\
\bottomrule
\end{tabular}
\end{table}

The layer-12 Matryoshka vs.\ BatchTopK gap on full absorption is $+0.031$, $+0.036$, and $-0.040$ across the three widths. From 16k to 32k, BatchTopK degrades from $0.063$ to $0.174$ on layer 12 while Matryoshka changes from $0.098$ to $0.134$. The 32k reversal is therefore driven by BatchTopK becoming much more absorption-prone at width, with per-letter wins at $14/26$ on full absorption and $13/26$ on fractional absorption (close to a binary split). At layer 18, BatchTopK has lower full absorption at every width. At layer 6, the 32k row is essentially tied ($0.163$ vs.\ $0.164$).

We repeat the layer-12 32k pair at seeds 50 and 51 (Table~\ref{tab:width_seeds}). Matryoshka has lower full absorption at seeds 49 and 51, and BatchTopK at seed 50. Matryoshka stays between $0.116$ and $0.134$, while BatchTopK ranges from $0.112$ to $0.174$, so most of the seed variation at this width comes from BatchTopK. On average Matryoshka is lower ($0.127$ vs.\ $0.146$), which points in the direction of the stability across widths reported for Matryoshka SAEs \cite{karvonen2025saebench}. The reversal is specific to layer 12 among the tested layers, however, and it does not reproduce on Llama-3.1-8B at 32k (Appendix~\ref{app:llama31_8b_check}), so we leave open how absorption in transcoders changes with width.

\begin{table}[H]
\centering
\small
\caption{Layer-12 32k Matryoshka vs.\ BatchTopK across three seeds. Lower is better.}
\label{tab:width_seeds}
\begin{tabular}{lccccc}
\toprule
& \multicolumn{2}{c}{Full abs. $\downarrow$} & \multicolumn{2}{c}{Frac. abs. $\downarrow$} & \\
\cmidrule(lr){2-3}\cmidrule(lr){4-5}
Seed & Matryoshka & BatchTopK & Matryoshka & BatchTopK & Lower full abs. \\
\midrule
49 & 0.1342 & 0.1739 & 0.0678 & 0.0957 & Matryoshka \\
50 & 0.1304 & 0.1123 & 0.0785 & 0.0699 & BatchTopK \\
51 & 0.1164 & 0.1515 & 0.0526 & 0.0785 & Matryoshka \\
\midrule
Mean & 0.1270 & 0.1459 & 0.0663 & 0.0814 & \\
\bottomrule
\end{tabular}
\end{table}

\subsection{Matryoshka prefix-ratio schedule}
\label{app:config_sensitivity}

The main \defaulttwo{} Matryoshka runs use dyadic cumulative prefixes $(1024, 2048, 4096, 8192, 16{,}384)$. The Gemma-2-2B SAE reference implementation from Bussmann et al.~\citep{bussmann2025matryoshka} uses cumulative ratios $(1/32, 3/32, 7/32, 15/32, 1)$, giving cumulative prefixes $(512, 1536, 3584, 7680, 16{,}384)$ at $m = 16{,}384$. We rerun layers 12 and 18 with this alternative schedule, holding everything else fixed.

\begin{table}[H]
\centering
\small
\caption{Matryoshka prefix-ratio sensitivity. Cells show full absorption / fractional absorption. Lower is better.}
\label{tab:saebench_prefix_sensitivity}
\begin{tabular}{lccc}
\toprule
Layer & BatchTopK \defaulttwo{} & Matryoshka \defaulttwo{} & Matryoshka with Bussmann et al.\ prefixes \\
\midrule
12 & 0.0628 / 0.0139 & 0.0983 / 0.0281 & 0.0798 / 0.0155 \\
18 & 0.0938 / 0.1095 & 0.1170 / 0.0710 & 0.0984 / 0.0681 \\
\bottomrule
\end{tabular}
\end{table}

The SAE-style schedule improves Matryoshka on layer 12 absorption and reduces layer-18 fractional absorption, but BatchTopK retains a lead on layer-12 full absorption, layer-12 fractional absorption, and layer-18 full absorption. Prefix ratios are a real sensitivity in Matryoshka transcoder training.

\subsection{Llama-3.1-8B}
\label{app:llama31_8b_check}

The cross-model check uses a 32k dictionary on Llama-3.1-8B \citep{grattafiori2024llama} with 500M Pile-uncopyrighted tokens, \texttt{top\_k}$=80$, no activation scaling, and the same dual-hook transcoder evaluation path as the Gemma grid. The overcompleteness ratio $m / d = 32{,}768 / 4096 = 8.0\!\times$ is comparable to the Gemma main grid ($16{,}384 / 2304 \approx 7.1\!\times$). The fraction of latents active per token, $L_0 / m \approx 0.24\%$, is lower than the Gemma layer-specific values of $0.58\%$ to $0.70\%$.

\begin{table}[H]
\centering
\small
\caption{Llama-3.1-8B Matryoshka vs.\ BatchTopK. Lower is better for FVU and absorption. Higher is better for first-letter F1@1. Absorption is omitted at layer 8 because only 18 of 26 first-letter probes passed the evaluator's $F_1 > 0.6$ threshold.}
\label{tab:llama31_8b_check}
\begin{tabular}{llccccc}
\toprule
Layer & Architecture & FVU $\downarrow$ & Eval $L_0$ & Full abs. $\downarrow$ & Frac. abs. $\downarrow$ & F1@1 $\uparrow$ \\
\midrule
\multirow{2}{*}{8}
  & Matryoshka & 0.8952 & 100.22 & --- & --- & 0.0824 \\
  & BatchTopK  & 0.9145 & 60.79  & --- & --- & 0.0811 \\
\midrule
\multirow{2}{*}{16}
  & Matryoshka & 0.8198 & 99.59  & 0.0894 & 0.0218 & 0.2062 \\
  & BatchTopK  & 0.8285 & 100.57 & \textbf{0.0599} & \textbf{0.0053} & 0.1801 \\
\midrule
\multirow{2}{*}{24}
  & Matryoshka & 0.7733 & 98.82  & 0.1007 & 0.0376 & 0.1207 \\
  & BatchTopK  & 0.7833 & 106.17 & \textbf{0.0430} & \textbf{0.0010} & 0.1195 \\
\bottomrule
\end{tabular}
\end{table}

Matryoshka has slightly lower FVU and slightly higher first-letter F1@1 on all three layers. BatchTopK has substantially lower full and fractional absorption on both layers where the absorption probes pass the evaluator threshold. The 16k Gemma ordering reproduces. The 32k Gemma reversal does not.

\subsection{GemmaScope public checkpoints}
\label{app:gemmascope}

GemmaScope is a public Gemma-2-2B JumpReLU transcoder release at width $16{,}384$ on \texttt{mlp\_post-RMSNorm} \citep{lieberum2024gemmascope}. Training corpus, optimizer schedule, sparsity coefficient, and seed are not disclosed in the GemmaScope release for the transcoder suite, so the row is reported as scale calibration. The local wrapper applies the threshold-gated activation directly with no additional runtime normalization. Evaluation uses our target-space reconstruction, absorption, and first-letter pipelines.

\begin{table}[H]
\centering
\small
\caption{GemmaScope public JumpReLU transcoder checkpoints on the five reported layers. Lower is better for FVU and absorption. Higher is better for first-letter F1@1.}
\label{tab:gemmascope_context}
\begin{tabular}{lccccc}
\toprule
Layer & FVU $\downarrow$ & Eval $L_0$ & Full abs. $\downarrow$ & Frac. abs. $\downarrow$ & F1@1 $\uparrow$ \\
\midrule
0    & 0.1105 & 133.37 & 0.1978 & 0.1654 & 0.3808 \\
6    & 0.5749 & 97.45  & 0.1102 & 0.0160 & 0.5775 \\
12   & 0.5092 & 105.63 & 0.0423 & 0.0009 & 0.1228 \\
18   & 0.3189 & 96.94  & 0.1274 & 0.0578 & 0.7046 \\
24   & 0.2675 & 97.19  & 0.0887 & 0.0026 & 0.1813 \\
\midrule
Mean & 0.3562 & 106.11 & 0.1133 & 0.0485 & 0.3934 \\
\bottomrule
\end{tabular}
\end{table}

\clearpage
\section*{NeurIPS Paper Checklist}

\begin{enumerate}

\item {\bf Claims}
    \item[] Question: Do the main claims made in the abstract and introduction accurately reflect the paper's contributions and scope?
    \item[] Answer: \answerYes{}
    \item[] Justification: The abstract and introduction state the main negative transfer result, the controlled Gemma-2-2B setting, and the scoped nature of the benchmark. The limitations section further narrows the generalization claim.

\item {\bf Limitations}
    \item[] Question: Does the paper discuss the limitations of the work performed by the authors?
    \item[] Answer: \answerYes{}
    \item[] Justification: Section~\ref{sec:limitations} discusses the single base model and why we chose it, the single 16k dictionary width (with a near-tie at layer 6 and a seed-dependent reversal at layer 12 at 32k), the single training recipe, the limited scope of the seed, prefix-ratio, and Llama-3.1-8B checks, the fact that the joint-loss test in \S\ref{sec:mechanism:joint} supports the mechanism for the level of absorption but not for the ordering between architectures, and the limited interpretability scope of first-letter absorption.

\item {\bf Theory assumptions and proofs}
    \item[] Question: For each theoretical result, does the paper provide the full set of assumptions and a complete (and correct) proof?
    \item[] Answer: \answerNA{}
    \item[] Justification: The paper is empirical and does not claim theoretical results; the displayed equations define the transcoder and Matryoshka objectives.

    \item {\bf Experimental result reproducibility}
    \item[] Question: Does the paper fully disclose all the information needed to reproduce the main experimental results of the paper to the extent that it affects the main claims and/or conclusions of the paper (regardless of whether the code and data are provided or not)?
    \item[] Answer: \answerYes{}
    \item[] Justification: Sections~\ref{sec:method} and~\ref{sec:results}, together with Appendices~\ref{app:implementation} and~\ref{app:training}, specify the model, hooks, data stream, tokenization, training budget, optimizer, sparsity settings, and evaluation adaptations.

\item {\bf Open access to data and code}
    \item[] Question: Does the paper provide open access to the data and code, with sufficient instructions to faithfully reproduce the main experimental results, as described in supplemental material?
    \item[] Answer: \answerYes{}
    \item[] Justification: Code, training and evaluation scripts, the exact configuration of every reported run, and step-by-step instructions are released at \url{https://github.com/qdng0/matryoshka-transcoders}. The README gives the command for each experiment. Gemma-2-2B, Llama-3.1-8B and the Pile subset we train on are public on Hugging Face.

\item {\bf Experimental setting/details}
    \item[] Question: Does the paper specify all the training and test details (e.g., data splits, hyperparameters, how they were chosen, type of optimizer) necessary to understand the results?
    \item[] Answer: \answerYes{}
    \item[] Justification: The main setup and appendices specify the train split, streaming dataset, tokenization, model hooks, batch sizes, optimizer, learning rate schedule, sparsity settings, and evaluation protocol.

\item {\bf Experiment statistical significance}
    \item[] Question: Does the paper report error bars suitably and correctly defined or other appropriate information about the statistical significance of the experiments?
    \item[] Answer: \answerNo{}
    \item[] Justification: The main grid is single-seed per cell, matching the protocol of Bussmann et al.~\cite{bussmann2025matryoshka} and Karvonen et al.~\cite{karvonen2025saebench}. Appendix~\ref{app:seed_check} re-runs layers 6, 12, and 18 at three seeds and reports all nine matched Matryoshka vs.\ BatchTopK gaps with their mean and standard deviation, together with a data-order control, and Appendix~\ref{app:width_sweep} repeats the layer-12 32k pair at three seeds. We report these as run-to-run variation and do not run significance tests.

\item {\bf Experiments compute resources}
    \item[] Question: For each experiment, does the paper provide sufficient information on the computer resources (type of compute workers, memory, time of execution) needed to reproduce the experiments?
    \item[] Answer: \answerYes{}
    \item[] Justification: Appendix~\ref{app:compute} reports the single-GPU hardware setting, the number of optimizer steps per 500M-token run, the reported-run count, the logged wall-clock range for completed runs, and an estimated total training budget of roughly $1.7\!\times\!10^{3}$ single-GPU hours, including the multi-seed, 32k-seed, and joint-loss runs added after submission.
    
\item {\bf Code of ethics}
    \item[] Question: Does the research conducted in the paper conform, in every respect, with the NeurIPS Code of Ethics \url{https://neurips.cc/public/EthicsGuidelines}?
    \item[] Answer: \answerYes{}
    \item[] Justification: The work analyzes public language-model activations and sparse-dictionary evaluations, does not involve human subjects, and does not introduce a deployed system or high-risk release.

\item {\bf Broader impacts}
    \item[] Question: Does the paper discuss both potential positive societal impacts and negative societal impacts of the work performed?
    \item[] Answer: \answerNo{}
    \item[] Justification: Methodology research with no model or dataset release and no deployed system. No direct path to negative applications.
    
\item {\bf Safeguards}
    \item[] Question: Does the paper describe safeguards that have been put in place for responsible release of data or models that have a high risk for misuse (e.g., pre-trained language models, image generators, or scraped datasets)?
    \item[] Answer: \answerNA{}
    \item[] Justification: The paper does not release a new high-risk model, generator, or scraped dataset.

\item {\bf Licenses for existing assets}
    \item[] Question: Are the creators or original owners of assets (e.g., code, data, models), used in the paper, properly credited and are the license and terms of use explicitly mentioned and properly respected?
    \item[] Answer: \answerYes{}
    \item[] Justification: Existing models, libraries, datasets, and API services used by the experiments are credited in Table~\ref{tab:assets}. The public code repository does not redistribute upstream model weights, raw datasets, API keys, or cached activation data, and it credits the third-party code it builds on in its notices file.

    \begin{table}[H]
    \centering
    \small
    \caption{Existing assets used in this work.}
    \label{tab:assets}
    \resizebox{\textwidth}{!}{
    \begin{tabular}{lllll}
    \toprule
    Type & Asset & Source & License / terms & Citation \\
    \midrule
    Model      & Gemma-2-2B             & \texttt{google/gemma-2-2b}                    & Gemma Terms of Use              & \cite{gemma2024gemma2} \\
    Model      & Llama-3.1-8B           & \texttt{meta-llama/Llama-3.1-8B}              & Llama 3.1 Community License     & \cite{grattafiori2024llama} \\
    Transcoder & Gemma Scope (JumpReLU) & \texttt{google/gemma-scope-2b-pt-transcoders} & CC BY 4.0                       & \cite{lieberum2024gemmascope} \\
    Code       & TransformerLens        & \texttt{TransformerLensOrg/TransformerLens}   & MIT                             & \cite{nanda2022transformerlens} \\
    Code       & SAEBench               & \texttt{adamkarvonen/SAEBench}                & No license specified            & \cite{karvonen2025saebench} \\
    Dataset    & The Pile stream        & \texttt{monology/pile-uncopyrighted}          & MIT (code) / mixed (data)       & \cite{gao2020pile} \\
    LLM judge  & GPT-4.1-nano           & OpenAI API                                    & OpenAI Terms of Use             & --- \\
    \bottomrule
    \end{tabular}
    }
    \end{table}

\item {\bf New assets}
    \item[] Question: Are new assets introduced in the paper well documented and is the documentation provided alongside the assets?
    \item[] Answer: \answerYes{}
    \item[] Justification: The public repository introduces runnable training and evaluation code and the exact configuration of every reported run, documented in \texttt{README.md} (layout, environment setup, training launchers, evaluation commands) and released under the MIT License. It does not redistribute trained checkpoints, activation caches, or upstream datasets and model weights.

\item {\bf Crowdsourcing and research with human subjects}
    \item[] Question: For crowdsourcing experiments and research with human subjects, does the paper include the full text of instructions given to participants and screenshots, if applicable, as well as details about compensation (if any)? 
    \item[] Answer: \answerNA{}
    \item[] Justification: The paper does not involve crowdsourcing experiments or human-subject research.

\item {\bf Institutional review board (IRB) approvals or equivalent for research with human subjects}
    \item[] Question: Does the paper describe potential risks incurred by study participants, whether such risks were disclosed to the subjects, and whether Institutional Review Board (IRB) approvals (or an equivalent approval/review based on the requirements of your country or institution) were obtained?
    \item[] Answer: \answerNA{}
    \item[] Justification: The paper does not involve crowdsourcing experiments or human-subject research.

\item {\bf Declaration of LLM usage}
    \item[] Question: Does the paper describe the usage of LLMs if it is an important, original, or non-standard component of the core methods in this research? Note that if the LLM is used only for writing, editing, or formatting purposes and does \emph{not} impact the core methodology, scientific rigor, or originality of the research, declaration is not required.
    \item[] Answer: \answerNo{}
    \item[] Justification: Any LLM assistance was limited to writing, editing, and formatting.

\end{enumerate}

\end{document}